%% file: main.tex
\PassOptionsToPackage{protrusion=false}{microtype}
\documentclass[11pt]{videococo}

\usepackage{xspace}
\usepackage{pifont}
\usepackage{array}
\usepackage{tabularx}
\usepackage{enumitem}
\DeclareRobustCommand{\bwgrad}{%
  \textcolor{gradstart!100!gradend}{B}%
  \textcolor{gradstart!91!gradend}{l}%
  \textcolor{gradstart!82!gradend}{e}%
  \textcolor{gradstart!73!gradend}{n}%
  \textcolor{gradstart!64!gradend}{d}%
  \textcolor{gradstart!55!gradend}{e}%
  \textcolor{gradstart!45!gradend}{r}%
  \textcolor{gradstart!36!gradend}{W}%
  \textcolor{gradstart!27!gradend}{o}%
  \textcolor{gradstart!18!gradend}{r}%
  \textcolor{gradstart!9!gradend}{k}%
  \textcolor{gradstart!0!gradend}{s}%
}
\DeclareRobustCommand{\benchbrand}{{\sffamily\bfseries\textcolor{cuhkdeeppurple}{B\scalebox{0.82}{LENDER}W\scalebox{0.82}{ORKS}}}\xspace}
\DeclareRobustCommand{\bench}{BlenderWorks\xspace}
\DeclareRobustCommand{\cmark}{{\color{teal!75!black}\ding{51}}}
\DeclareRobustCommand{\xmark}{{\color{gray!70}\ding{55}}}
\DeclareRobustCommand{\pmark}{{\color{amber!80!black}$\triangle$}}
\DeclareRobustCommand{\thdr}[1]{\raisebox{0.58\normalbaselineskip}[0pt][0pt]{\textbf{#1}}}
\definecolor{amber}{HTML}{D98245}

\input{numbers}

\title{\texorpdfstring{\raisebox{-0.22\height}{\includegraphics[height=1.65em]{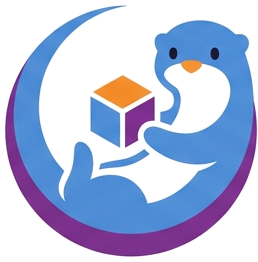}}\hspace{0.32em}\bwgrad}{BlenderWorks}: Can Multimodal Agents Do Real Work in Blender?}

\author[1,*]{Tianfei~Ren}
\author[*]{Minhao~Jing}
\author[2,*]{Haodong~Li}
\author[1]{Yiran~Zhu}
\author[1]{Zhen~Fang}
\author[3]{Bo~Zhao}
\author[4]{Xiuyang~Wu}
\author[5]{Chenxi~Sun}
\author[]{Hai~Huang}
\author[]{Yan~Feng}
\author[1]{Hengyi~Wang}
\author[1]{Xinge~Peng}
\author[1]{Yongxuan~Lv}
\author[1]{Ruibing~Wang}
\author[4]{Yuzhu~Wang}
\author[5]{Yao~Zhang}
\author[1]{Lin~Chen}
\author[1]{Zehui~Chen}
\author[1]{Jie~Huang}
\author[1,\dagger]{Feng~Zhao}

\affiliation[1]{USTC}
\affiliation[2]{CUHK}
\affiliation[3]{FDU}
\affiliation[4]{THU}
\affiliation[5]{UESTC}

\contribution[*]{Equal contribution}
\contribution[\dagger]{Corresponding author}

\abstract{Multimodal coding agents can already generate plausible 3D assets and scenes in Blender, but whether they can handle real production work remains unclear. A working 3D project is far more than a convincing render: favorable camera angles can hide geometric errors, non-rigid motion, or unintended edits to intact components. We introduce \benchbrand, a benchmark grounded in real engineering practice for end-to-end 3D work in Blender. Comprising \numTasks tasks curated from measured drawings, technical manuals, and patents, it spans three core workflows: from-scratch construction (\textbf{Build}), procedural and driven animation (\textbf{Animate}), and scene diagnosis and repair (\textbf{Revise}). To verify open-ended scenes with exact 3D precision, we propose a two-stage \textbf{Bind-then-Probe} protocol: a \textbf{Bind} stage maps custom-named objects and hierarchies to semantic parts; a \textbf{Probe} stage then runs \numChecks executable checks on 3D geometry, kinematics, baseline preservation, and orthographic form. Benchmarking \numModels frontier models shows that GPT-6.2 Sol leads at \gptSixTwoOverallShort, followed by GPT-6.1 Sol (\gptSixOneOverallShort) and Kimi K3.1 Pro (\kimiProOverallShort). However, even the strongest models solve fewer than half of the tasks completely (\gptSixTwoFullPassPct), struggling with cross-view 3D coherence, rigid-body motion, and non-destructive editing. By separating plausible visuals from working deliverables, \bench offers a diagnostic testbed for reliable 3D engineering.}

\date{December 2026}
\checkdata[Project Page]{\url{https://nopnor.github.io/BlenderWorks/}}
\checkdata[Code]{\url{https://github.com/nopnor/BlenderWorks}}
\checkdata[Dataset]{\url{https://huggingface.co/datasets/rentianfei122/BlenderWorks}}

\begin{document}
\maketitle

\input{sections/1_intro}
\input{sections/2_design}
\input{sections/3_protocol}

\input{sections/4_experiments}

\titlespacing*{\paragraph}{0pt}{1.5ex}{1em}
\input{sections/5_related}
\input{sections/6_conclusion}

\bibliographystyle{unsrtnat}
\bibliography{references}

\clearpage
\makeatletter
\setlength{\@fptop}{0pt}
\makeatother
\beginappendix
\input{sections/A_appendix}

\end{document}

%% file: numbers.tex
\newcommand{\numTasks}{67\xspace}
\newcommand{\numBuildTasks}{17\xspace}
\newcommand{\numAnimateTasks}{22\xspace}

\newcommand{\numAnimateScratch}{5\xspace}
\newcommand{\numReviseTasks}{28\xspace}
\newcommand{\numStarterTasks}{45\xspace}
\newcommand{\numArchivalDocs}{61\xspace}
\newcommand{\numInputFiles}{387\xspace}
\newcommand{\numRefDocs}{342\xspace}
\newcommand{\numChecks}{505\xspace}
\newcommand{\numOpChecks}{487\xspace}
\newcommand{\numVlmChecks}{18\xspace}
\newcommand{\numBuildChecks}{145\xspace}
\newcommand{\numBuildGeomChecks}{127\xspace}
\newcommand{\numBuildVlmChecks}{18\xspace}
\newcommand{\numAnimateChecks}{133\xspace}

\newcommand{\numReviseChecks}{227\xspace}

\newcommand{\numTargetChecks}{415\xspace}
\newcommand{\numKeepChecks}{90\xspace}
\newcommand{\numFastContracts}{43\xspace}
\newcommand{\numModels}{8\xspace}
\newcommand{\numTotalSlots}{536\xspace}
\newcommand{\numDeliveredSlots}{531\xspace}
\newcommand{\numMissingSlots}{5\xspace}
\newcommand{\numFastRuns}{332\xspace}
\newcommand{\fastRunsPct}{62.5\%\xspace}
\newcommand{\numAgentRuns}{199\xspace}
\newcommand{\agentRunsPct}{37.5\%\xspace}
\newcommand{\numNearMissRuns}{102\xspace}
\newcommand{\numNearMissFails}{128\xspace}
\newcommand{\numReviseDelivered}{223\xspace}
\newcommand{\numReviseReg}{67\xspace}
\newcommand{\revRegPct}{30.0\%\xspace}
\newcommand{\revFullPassPct}{33.6\%\xspace}

\newcommand{\revKeepRange}{79.4\%--93.2\%\xspace}
\newcommand{\revRepairRange}{59.1\%--86.0\%\xspace}

\newcommand{\gptSixTwoOverall}{81.36\%\xspace}
\newcommand{\gptSixTwoOverallShort}{81.4\%\xspace}

\newcommand{\gptSixTwoAnimate}{92.88\%\xspace}

\newcommand{\gptSixTwoFullPass}{33/67\xspace}
\newcommand{\gptSixTwoFullPassPct}{49.3\%\xspace}
\newcommand{\gptSixOneOverall}{79.57\%\xspace}
\newcommand{\gptSixOneOverallShort}{79.6\%\xspace}

\newcommand{\gptSixOneBuild}{83.34\%\xspace}

\newcommand{\gptSixOneAnimate}{81.16\%\xspace}

\newcommand{\kimiProOverall}{71.54\%\xspace}
\newcommand{\kimiProOverallShort}{71.5\%\xspace}

\newcommand{\gptFiveSixOverall}{70.81\%\xspace}

\newcommand{\gptFiveSixAnimate}{90.45\%\xspace}

\newcommand{\gptFiveSixFullPassPct}{35.8\%\xspace}
\newcommand{\kimiOffOverall}{69.16\%\xspace}

\newcommand{\dpskOverall}{67.70\%\xspace}

\newcommand{\dpskAnimate}{89.43\%\xspace}

\newcommand{\doubaoOverall}{62.26\%\xspace}

\newcommand{\glmOverall}{61.93\%\xspace}

\newcommand{\glmFullPassPct}{25.4\%\xspace}

%% file: sections/1_intro.tex
\section{Introduction}
\label{sec:intro}

A plausible render is a poor proxy for real 3D work. Multimodal coding agents can increasingly write Python scripts, inspect viewport renders, and manipulate Blender scenes to produce convincing images, but practical production demands far more than an asset or scene that looks right from a single camera angle. Real 3D work spans the full lifecycle of a working project: constructing multi-part structures from measured references (\textbf{Build}), animating driven mechanisms and multi-step procedures (\textbf{Animate}), and diagnosing or repairing existing scenes without disturbing intact components (\textbf{Revise}). Across all three workflows, the deliverable is not a static image, but a structured Blender project whose dimensions, clearances, and kinematics hold when reopened, measured, and revised.

\begin{figure}[!t]
\centering
\includegraphics[width=0.99\textwidth]{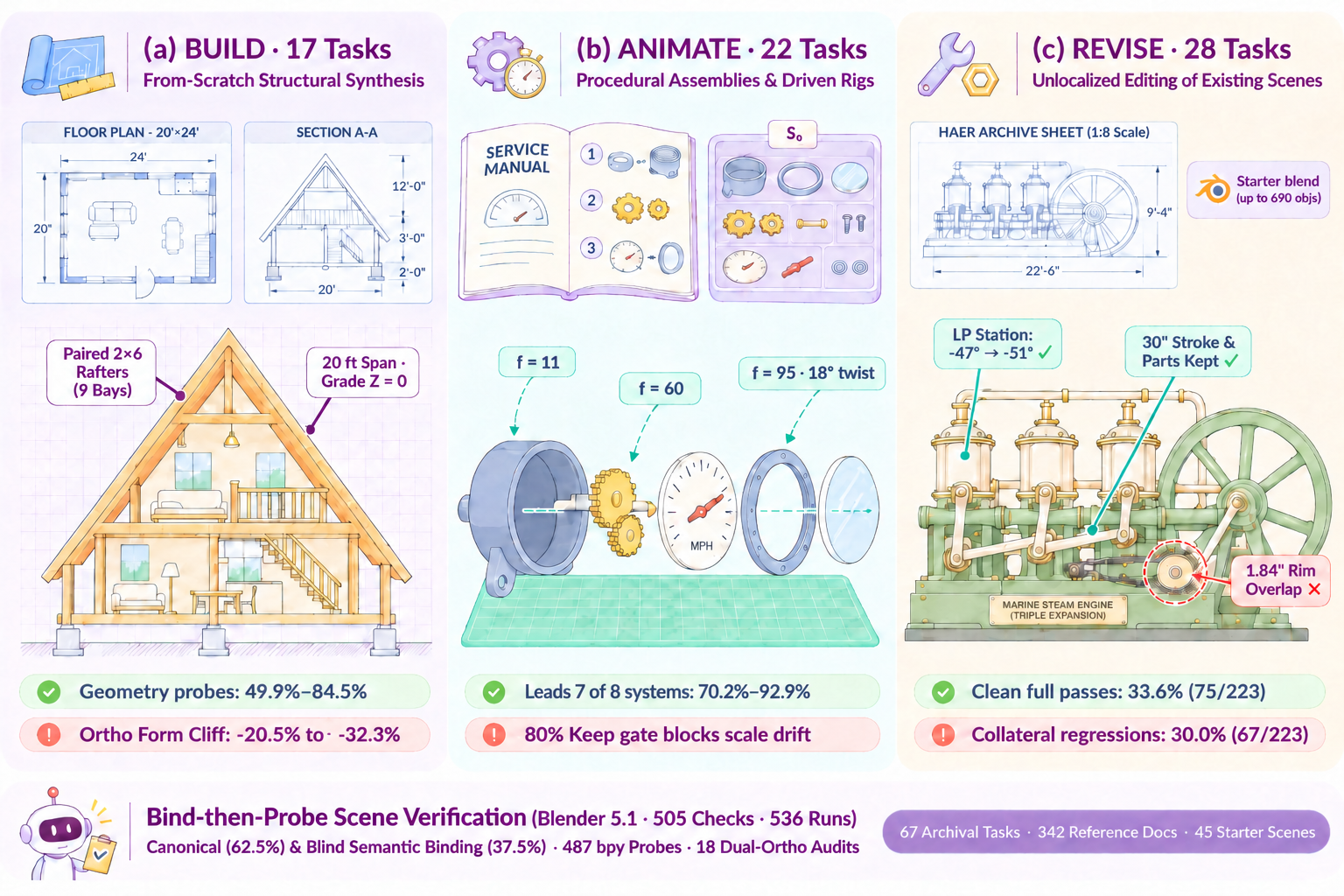}
\caption{\textbf{Overview of \bench across three archive-grounded 3D workflows.} \textbf{(a) Build} (\numBuildTasks tasks): full-scale construction from multi-view drawings. \textbf{(b) Animate} (\numAnimateTasks): driven mechanisms, assemblies, and camera schedules. \textbf{(c) Revise} (\numReviseTasks): diagnosing and repairing existing scenes without collateral regressions. Bind-then-Probe verification (\numChecks checks across \numTotalSlots runs) decouples part binding from deterministic world-space probes and Dual-Ortho Form Audits.}
\label{fig:overview}
\end{figure}

However, existing benchmarks only partially test this standard: in practice, few combine engineering precision with real 3D scene complexity. CAD and drawing suites such as DrawScore~\cite{chen2026drawscore} and CivilCADBench~\cite{zheng2026civilcadbench} enforce strict technical tolerances, but remain confined to single-part solids or 2D CAD layers rather than multi-hundred-object 3D assemblies. Conversely, recent 3D scene and editing benchmarks, including BlenderGym~\cite{gu2025blendergym}, 3DCodeEdit~\cite{wang20263dcodeedit}, ReWorldBench~\cite{wang2026reworld}, Code4Scene~\cite{ye2026code4scene}, and BlenderWorld~\cite{fang2026blenderworld}, extend to procedural assets, realistic multi-object scenes, and engine-native editing. Even so, their tasks rely primarily on open-ended prompts, visual references, or asset catalogs, leaving specification-driven construction, driven kinematics, and unlocalized scene repair largely underexplored.

Verifying real 3D deliverables presents an equally hard dilemma between modeling freedom and physical precision. Hardcoded scene scripts assume fixed object names, hierarchies, or modifier stacks, falsely rejecting valid solutions built with different modeling styles. Render- and VLM-based protocols such as BlenderGym~\cite{gu2025blendergym} and 3DCodeEdit~\cite{wang20263dcodeedit} avoid rigid lookups by grading 2D views, but forgiving camera angles hide critical 3D defects such as an oversized roof span, non-rigid motion, or chain links cutting into a sprocket rim (\Cref{fig:overview}c). Even hybrid protocols that add agentic scene inspection to open-ended rubrics~\cite{fang2026blenderworld} lack deterministic engineering tolerances and paired baseline regression checks. Inspired by software and computer-use benchmarks that verify post-execution state with target and regression tests~\cite{jimenez2024swebench,xie2024osworld}, reliable 3D evaluation requires representation-tolerant scene probing anchored to source specifications and project baselines.

\begin{figure}[!t]
\centering
\includegraphics[width=0.99\textwidth]{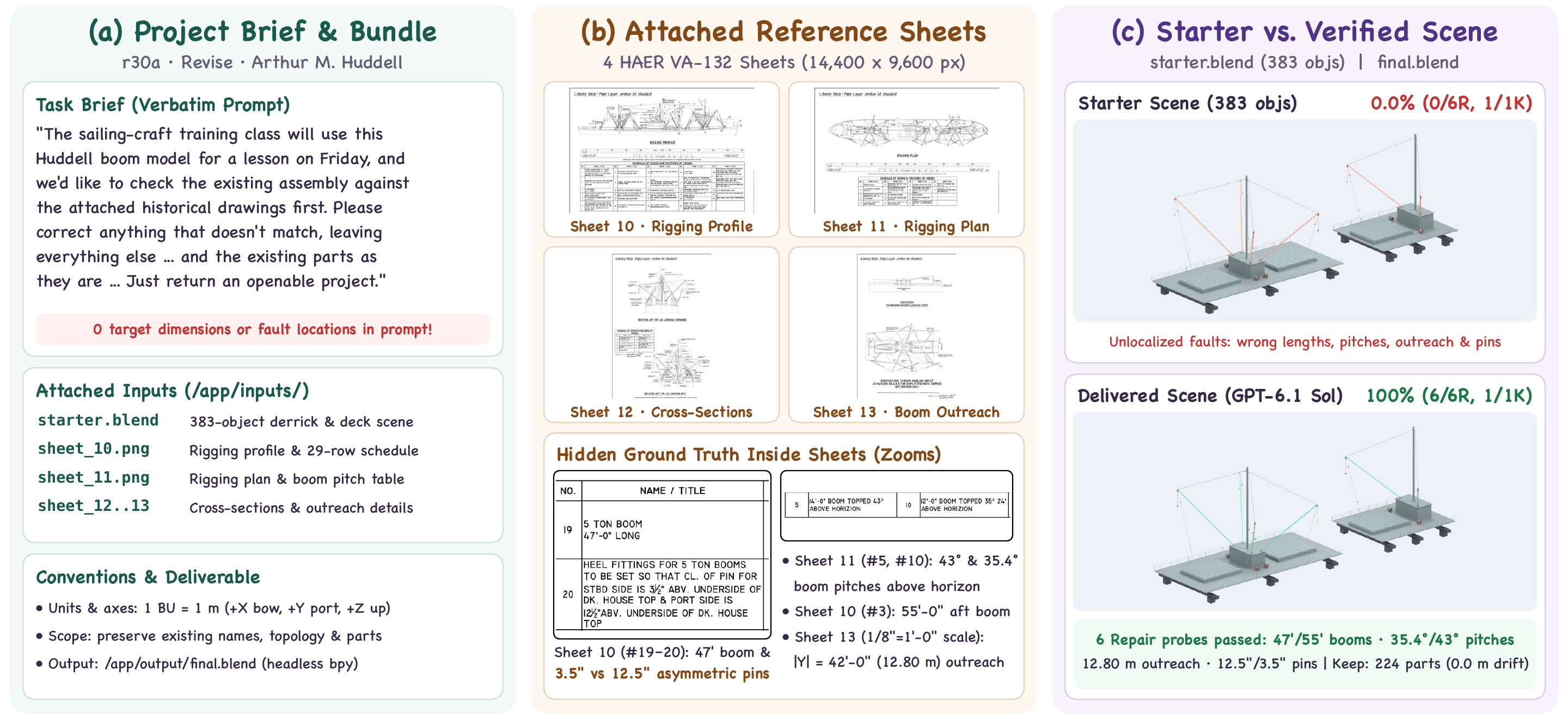}
\caption{\textbf{Anatomy of a single \bench task (\texttt{r30a}, \emph{Liberty Ship Arthur M.\ Huddell}, HAER VA-132).} \textbf{(a)}~The project brief supplies a concise work request, read-only input files, and coordinate conventions without pre-localizing faults or giving target dimensions. \textbf{(b)}~Ground-truth specifications reside inside four $14{,}400\times 9{,}600$ HAER sheets, requiring cross-sheet extraction of $47'$ and $55'$ boom lengths, $35.4^\circ$ and $43^\circ$ pitches, $12.80\text{ m}$ outreach, and asymmetric port/starboard heel-pin heights ($12.5''$ vs.\ $3.5''$). \textbf{(c)}~Starting from a $383$-object scene $S_0$ ($0/6$ Repair, $1/1$ Keep), a full-pass deliverable $\hat{S}$ resolves all six geometric discrepancies while keeping all $224$ checked deckhouse, hatch, mast, winch, and railing objects untouched.}
\label{fig:task-anatomy}
\end{figure}

We introduce \bench, a benchmark grounded in real engineering practice for end-to-end 3D work in Blender across \textbf{Build} (\numBuildTasks), \textbf{Animate} (\numAnimateTasks), and \textbf{Revise} (\numReviseTasks) (\Cref{fig:overview}). Its \numTasks tasks draw on \numArchivalDocs reference sets (\numRefDocs pages in total) from Historic American Buildings Survey and Historic American Engineering Record (HABS/HAER) measured drawings, U.S.\ Department of Agriculture (USDA) building plans, mechanical service manuals, patents, kinematics handbooks, field surveys, and Apollo checklists. Rather than relying on open-ended creative prompts or visual references~\cite{gu2025blendergym,fang2026blenderworld}, \bench structures each task as a specification-dense engineering assignment combining a concise work brief, multi-sheet technical references, and an optional starter project (\Cref{fig:task-anatomy}). Nearly every task ($66/\numTasks$) bundles multiple sheets encoding dimension chains, scale bars, cross-sections, tooth counts, and procedures, paired on \numStarterTasks tasks with starter Blender scenes of up to $690$ objects.

To evaluate delivered scenes accurately across diverse modeling styles, we pair every task with \textbf{Bind-then-Probe} verification, separating part identification from physical scoring. First, a zero-scoring \textbf{Bind} stage maps scene objects to semantic part slots via pattern matching or specification-blind alignment, preventing false rejects from custom names, hierarchies, or modifiers. Second, a \textbf{Probe} stage runs \numChecks baseline-calibrated checks combining native Blender world-space probes (geometry, driven kinematics, and untouched-part preservation) with standardized \textbf{Dual-Ortho Form Audits}. Together, these probes catch dimensional, kinematic, and regression errors hidden in 2D renders, while the orthographic audits catch malformed exterior shells that local geometry checks alone can miss. Blind human audits ($90.0\%$ form agreement; $97.1\%$ binding accuracy) alongside geometry-preserving perturbation tests confirm that these checks reflect genuine scene defects rather than verifier noise (\Cref{sec:protocol}).

We evaluate \numModels frontier models on \bench across \numTotalSlots runs and observe a sharp gap between partial credit and working 3D deliverables: top models reach mean scores up to \gptSixTwoOverallShort, but even the strongest models solve fewer than half of the tasks completely (\gptSixTwoFullPassPct; \Cref{sec:experiments}). Failure analysis across workflows pinpoints why high partial scores rarely yield usable scenes (\Cref{fig:real-cases,fig:anim-revise-cases,fig:workflow-diag}). On \textbf{Build}, six of eight models suffer a $20.5\%$--$32.3\%$ \textbf{Geometry-to-Form Cliff}, passing dimensional probes while producing malformed 3D shells; on \textbf{Animate} and \textbf{Revise}, agents stretch rigid parts by up to $56.4\%$ to hit motion endpoints, corrupt untouched components on \revRegPct of edits, and fail 3D clearance routing ($0/\numModels$). A nine-task paired ablation further shows that supplying transcribed archival facts fixes isolated reading errors without raising overall scores, placing the primary bottleneck in 3D spatial and kinematic execution.

Our main contributions are summarized as follows:
\begin{enumerate}[label=\arabic*), leftmargin=1.8em, itemsep=2.5pt, parsep=0pt, topsep=3pt]
    \item \textbf{Engineering-grounded 3D project benchmark.} We introduce \bench, a suite of \numTasks tasks curated from \numArchivalDocs primary technical records and \numStarterTasks starter projects (median $167$, up to $690$ objects), unifying Build, Animate, and Revise under baseline-calibrated Blender deliverables (\Cref{sec:design}).
    \item \textbf{Calibrated Bind-then-Probe verification.} We propose a two-stage verifier that decouples zero-scoring part alignment from \numOpChecks deterministic \texttt{bpy} probes and \numVlmChecks \textbf{Dual-Ortho Form Audits}, validated via blind human audits and representation-invariance tests (\Cref{sec:protocol}).
    \item \textbf{Systematic evaluation and failure diagnosis.} Benchmarking \numModels frontier models across \numTotalSlots runs alongside a paired archival-fact ablation quantifies the gap between partial credit and full delivery, isolating core bottlenecks in cross-view 3D coherence, rigid-body motion, and non-destructive editing (\Cref{sec:experiments}).
\end{enumerate}

%% file: sections/2_design.tex
\section{Benchmark Design and Construction}
\label{sec:design}

\bench models technical 3D production workflows in which correctness is defined by external engineering records and existing project baselines rather than open-ended aesthetic preference. Each task is a tuple $\mathcal{T} = (I, \mathcal{D}, S_0)$ (\Cref{fig:task-anatomy}), pairing a concise project brief $I$ with a read-only bundle of technical reference sheets $\mathcal{D}$ and an optional starter Blender~5.1 project $S_0$ ($S_0 = \varnothing$ on from-scratch tasks). Running inside an isolated headless environment with command-line and Python API (\texttt{bpy}) access, the agent inspects $\mathcal{D}$ and $S_0$ and delivers a structured project file $\hat{S}$ (\texttt{final.blend}).

Every project brief $I$ separates domain ground truth from coordinate conventions. Target dimensions, member cross-sections, gear ratios, clearances, and procedural step sequences reside exclusively in the reference bundle $\mathcal{D}$ rather than in the prompt; a compact conventions block specifies only world units, coordinate origin, animated frame window, and top-level naming conventions where applicable.

\input{tables/tab1_dataset}

\subsection{Three Core Production Workflows}

As summarized in \Cref{tab:dataset}, the \numTasks tasks span three core 3D production workflows:

\paragraph{Build: From-scratch structural construction (\numBuildTasks tasks, \numBuildChecks checks).}
Build tasks supply no starter project ($S_0 = \varnothing$). Agents receive orthographic architectural or engineering drawing sets and construct a full-scale 3D structure from an empty scene. Tasks require cross-view geometric reconciliation: floor plans establish horizontal bays and foundation piers, elevations govern vertical tiers and window or door openings, and cross-sections or enlarged details specify member gauges, roof pitches, and interior framing across historic lenticular trusses, tapered masonry watertowers, and timber agricultural buildings.

\paragraph{Animate: Driven mechanisms and multi-step procedures (\numAnimateTasks tasks, \numAnimateChecks checks).}
Animate tasks evaluate driven motion and procedural sequences governed by service manuals, patents, kinematics handbooks, and operational checklists. Fifteen tasks provide an unanimated starter project $S_0$, and two mechanism-display tasks (\texttt{a16a}, \texttt{a16d}) supply baseline input-drive actions that agents must couple to downstream gear trains and planetary frames. Across mechanical teardowns, diesel pump timing, folding linkages, and lunar photography schedules, fixed stage fixtures and rigid-body scales must remain intact. The remaining \numAnimateScratch tasks provide printed mechanism plates with $S_0 = \varnothing$, requiring agents to model mating profiles from scratch and author rigid kinematic cycles.

\paragraph{Revise: Diagnosing and repairing existing scenes (\numReviseTasks tasks, \numReviseChecks checks).}
Every Revise task pairs an existing project $S_0$ with authoritative drawings, surveys, or scaled reference photographs, instructing the agent to repair out-of-spec components against $\mathcal{D}$ while leaving intact structures untouched. Project briefs do not pre-localize which objects contain errors: agents must programmatically audit $S_0$ against $\mathcal{D}$ across rigged propulsion machinery, historic timber and masonry buildings, topographic reliefs, and dense multi-hundred-object collection rooms without introducing collateral regressions.

\subsection{Archival Source Curation and Starter Scene Authoring}

\paragraph{Curating \numTasks tasks from \numArchivalDocs technical reference sets.}
We screened public-domain and open-license engineering archives, including Library of Congress HABS/HAER measured drawings, USDA Cooperative Farm Building plans, U.S.\ Army technical manuals, USPTO patents, kinematics handbooks, NASA Apollo surface procedures, U.S.\ Geological Survey topographic quadrangles, and scaled museum photography. Tasks were selected under three criteria: (i)~\textbf{verifiable quantitative specification}, requiring printed dimension chains, graphic scale bars, tooth counts, or numbered operational stages; (ii)~\textbf{multi-sheet visual dependence}, excluding tasks solvable from text or a single silhouette; and (iii)~\textbf{clean open licensing} under public domain, CC0, or CC~BY~4.0 terms. In total, $66/\numTasks$ tasks bundle two or more visual sheets or technical PDFs (\numRefDocs reference sheets across \numInputFiles input files, with only \texttt{r24d} governed by a single manual). Five HABS/HAER drawing sets are paired across from-scratch Build and starter-backed Revise tasks, with all target dimensions derived directly from printed dimension chains and graphic scale bars rather than 3D scans.

\paragraph{Authoring starter projects and planted Revise faults.}
All \numStarterTasks starter \texttt{.blend} files (released under CC0) were procedurally authored and verified in Blender with zero external asset dependencies, spanning $4$ to $690$ objects (median $167$; \Cref{tab:dataset}). On starter-backed Animate tasks, $S_0$ supplies aligned component meshes, parenting hierarchies, and static reference fixtures (with pre-keyed input drives on \texttt{a16a} and \texttt{a16d}). On Revise tasks, we first constructed a specification-compliant reference scene aligned to the archival plates (including driver expressions and gear ratios where applicable) and introduced targeted mismatches verified by $2$--$11$ Repair checks per task while leaving surrounding components intact. Planted faults span five engineering categories: (1)~axial station offsets (e.g., shifting a low-pressure cylinder from $-51\text{ in}$ to $-47\text{ in}$), (2)~wrong inner bores or member cross-sections, (3)~truncated or mis-centered sub-assemblies, (4)~multi-body spatial collisions (e.g., chain links cutting $1.84\text{ in}$ inside a sprocket rim), and (5)~simplified placeholders omitting drawn lattice, stair, or relief features.

\subsection{Verification Criteria and Baseline Calibration}

\paragraph{Check derivation and tolerance design.}
Each task pairs its reference bundle with binary pass/fail checks (\Cref{tab:checks}) governed by three design rules. First, under \textbf{traceable specification scope}, every target check (\numTargetChecks in total: $397$ target probes plus \numVlmChecks Dual-Ortho Form Audits; \Cref{tab:dataset}) cites an explicit drawing dimension, manual step, or brief convention and never grades unrequested detailing. Second, \textbf{source-matched tolerances} reflect how precisely each quantity can be read from the source, such as $\pm 2\%$ on machined cylinder bores, $\pm 1.0\text{--}1.5\text{ in}$ on $12.5\text{ px/in}$ graphic scale bars (\texttt{r24a}), and $\pm 0.15\text{--}0.20\text{ m}$ (or $\pm 0.30\text{--}0.60\text{ ft}$) on full-building spans. Third, \textbf{target-preservation separation} partitions the \numTargetChecks target checks from \numKeepChecks \texttt{Keep} probes that guard untouched components, timeline windows, rigid-body scales, and working kinematic drivers.

\paragraph{Baseline calibration against unmodified starters.}
Before evaluating any model, we verify each task suite against its unmodified baseline $S_0$ (or an empty scene when $S_0 = \varnothing$). On Revise, an untouched starter $S_0$ must fail every \texttt{Repair} check and pass every \texttt{Keep} check (e.g., $0/8$ Repair and $4/4$ Keep on \texttt{r24a}; \Cref{fig:wapama}). On starter-backed Animate, $S_0$ satisfies baseline preservation without passing the requested motion sequences ($0/17$ full passes), while an empty scene scores $0$ on every from-scratch task.

%% file: tables/tab1_dataset.tex
\begin{table}[!htbp]
\centering
\caption{Composition of \bench across three production workflows (67 tasks, 505 scene checks). Starter-backed tasks supply CC0 Blender~5.1 scenes ($S_0$, 4--690 objects, median 167; 117--690, median 261.5 across Revise); 43 tasks (42 of the 45 starter-backed tasks plus \texttt{a23a}) support zero-LLM Canonical Binding. \textbf{Target Probes} (397) and \textbf{Keep Probes} (90) sum to all 487 deterministic \texttt{bpy} checks.}
\label{tab:dataset}
\footnotesize
\setlength{\tabcolsep}{4.5pt}
\renewcommand{\arraystretch}{1.18}
\begin{tabularx}{\textwidth}{l*{8}{>{\raggedleft\arraybackslash}X}}
\toprule
\rowcolor{tbldirect}
 & & & \textbf{Ref.} & \textbf{Canon.} & \textbf{Target} & \textbf{Form} & \textbf{Keep} & \textbf{Total} \\
\rowcolor{tbldirect}
\thdr{Workflow} & \thdr{Tasks} & \thdr{Starters} & \textbf{Sheets} & \textbf{Bind} & \textbf{Probes} & \textbf{Audits} & \textbf{Probes} & \textbf{Checks} \\
\midrule
\textbf{Build} (from-scratch plans) & 17 & 0 & 135 & 0 & 127 & 18 & --- & 145 \\
\textbf{Animate} (motion \& rigs) & 22 & 17 & 92 & 18 & 106 & 0 & 27 & 133 \\
\textbf{Revise} (existing scenes) & 28 & 28 & 115 & 25 & 164 & 0 & 63 & 227 \\
\midrule
\rowcolor{tblours}
\textbf{Total (\bench)} & \textbf{67} & \textbf{45} & \textbf{342} & \textbf{43} & \textbf{397} & \textbf{18} & \textbf{90} & \textbf{505} \\
\bottomrule
\end{tabularx}
\end{table}

%% file: sections/3_protocol.tex
\section{Bind-then-Probe Scene Verification}
\label{sec:protocol}

\begin{figure}[!htbp]
\centering
\includegraphics[width=0.99\textwidth]{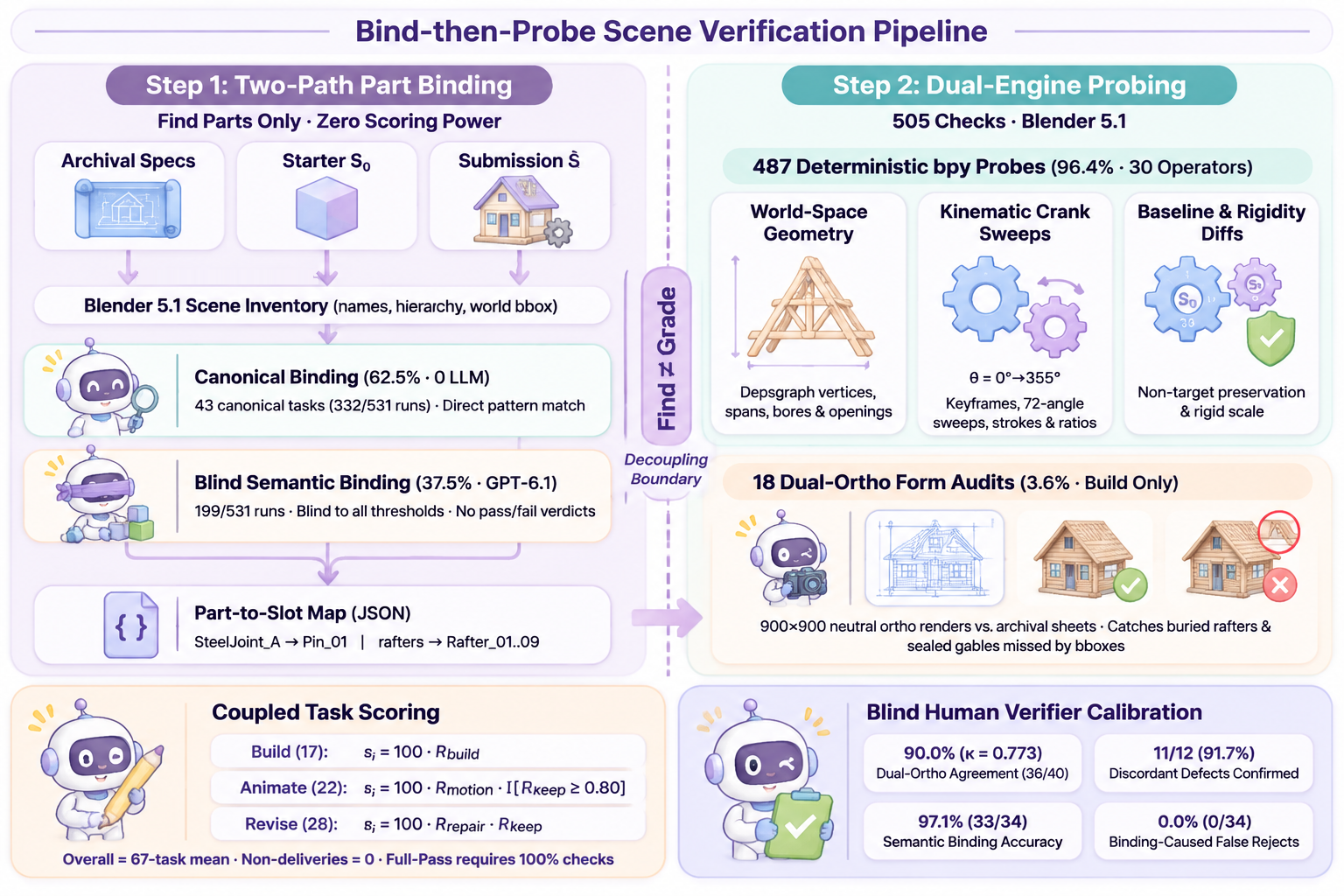}
\caption{\textbf{Bind-then-Probe scene verification pipeline.} \textbf{Step~1 (left):} Scene inventory extraction routes canonical names through zero-LLM \textbf{Canonical Binding} (\fastRunsPct of delivered runs) and invokes \textbf{Blind Semantic Binding} (\agentRunsPct) otherwise, emitting only a \texttt{Part-to-Slot} JSON map across the decoupling boundary. \textbf{Step~2 (right):} Bound slots run \numOpChecks deterministic \texttt{bpy} probes ($96.4\%$) across world-space geometry, driven kinematics, and baseline diffs, paired on Build tasks with \numVlmChecks \textbf{Dual-Ortho Form Audits} ($3.6\%$) before coupled scoring (\Cref{eq:scoring}).}
\label{fig:protocol}
\end{figure}

Given a delivered project $\hat{S}$, verification must enforce strict engineering tolerances without constraining how an agent names, groups, or constructs individual meshes. \bench achieves this through \textbf{Bind-then-Probe verification} (\Cref{fig:protocol}), which decouples zero-scoring \emph{semantic part binding} from \emph{native 3D probing} and pairs Build geometry probes with \emph{Dual-Ortho Form Audits}.

\subsection{Two-Path Binding, World-Space Probing, and Coupled Scoring}

\paragraph{Step 1: Two-path part binding.}
For each delivered project $\hat{S}$, headless Blender~5.1 extracts a structured scene inventory (object name, type, parent, and evaluated world-space bounding box) and aligns scene objects (e.g., custom-named \texttt{SteelJoint\_A}) to the task's semantic part slots (\Cref{tab:checks}). On \numFastContracts tasks ($42$ of the \numStarterTasks starter-backed tasks plus \texttt{a23a}, whose brief fixes a canonical top-level name), \textbf{Canonical Binding} resolves all slots directly against the inventory with zero LLM calls, covering \fastRunsPct of delivered runs (\numFastRuns/\numDeliveredSlots). Whenever canonical patterns are absent or unmatched (\agentRunsPct), \textbf{Blind Semantic Binding} (\texttt{GPT-6.1 Sol}, \texttt{reasoning.\allowbreak effort=\allowbreak medium}) maps scene objects (including designated cameras) to part slots in JSON. This binder is \emph{blind} to all check thresholds and emits no pass/fail verdicts; it only aligns object names to slots.

\paragraph{Step 2: Four check families.}
Once slots are bound, verification evaluates four check families covering \textbf{Geometry}, \textbf{Motion}, \textbf{Preservation}, and \textbf{Form}. Together, these span \numOpChecks deterministic \texttt{bpy} checks ($96.4\%$ of all \numChecks) built from $30$ reusable operators (\Cref{app:protocol}) plus \numVlmChecks Dual-Ortho Form Audits:
\begin{itemize}
    \item \textbf{Geometry.} Deterministic \texttt{bpy} probes query evaluated world-space vertices over Blender's dependency graph (resolving modifiers, booleans, and instancing) to verify footprint spans, elevation slices, cylinder bores, curved profiles, and wall openings with millimeter precision, regardless of mesh construction style.
    \item \textbf{Motion.} On keyframed scenes, probes step timeline frames to check multi-stage trajectories, clearances, and causal order. On driver-rigged mechanisms, custom sweeps inject standardized input angles (e.g., $72$ crank steps across $0^\circ\text{--}355^\circ$ in \texttt{r24a}) to measure stroke amplitudes, phase offsets, and gear ratios directly from the evaluated rig.
    \item \textbf{Preservation.} On starter-backed tasks, differential probes compare $S_0$ against $\hat{S}$ to verify that non-target meshes and fixtures remain intact, while rigidity probes enforce playback frame windows and rigid-body scale stability across all Animate tasks.
    \item \textbf{Form.} Because local geometric probes can pass visually malformed shells, every Build task renders two fixed $900\times 900$ orthographic views under neutral studio lighting and runs $1$--$2$ binary \textbf{Dual-Ortho Form Audits} (\numVlmChecks checks across \numBuildTasks tasks, using the same VLM configuration) against the reference elevation sheets. Because motion, clearances, and baseline preservation in Animate and Revise are verified deterministically in \texttt{bpy}, these \numVlmChecks Form Audits act strictly as a shell safeguard on from-scratch Build.
\end{itemize}

\input{tables/tab2_checks}

\paragraph{Coupled task and benchmark scoring.}
For a Build task, let $R_{\text{build}}(\hat{S})$ be the unweighted pass rate across its geometric probes and Dual-Ortho Form Audits. For Animate and Revise tasks (\Cref{tab:dataset}), let $R_{\text{motion}}(\hat{S})$ and $R_{\text{repair}}(\hat{S})$ be the target pass rates and $R_{\text{keep}}(\hat{S})$ be the Keep pass rate (every Animate task includes $\ge 1$ Keep probe). Each task score $s_i(\hat{S}) \in [0, 100]$ is:
\begin{equation}
s_i(\hat{S}) = 100 \times
\begin{cases}
R_{\text{build}}(\hat{S}), & \text{if } i \in \text{Build}, \\[4pt]
R_{\text{motion}}(\hat{S}) \cdot \mathbb{I}\!\left[R_{\text{keep}}(\hat{S}) \ge 0.80\right], & \text{if } i \in \text{Animate}, \\[4pt]
R_{\text{repair}}(\hat{S}) \cdot R_{\text{keep}}(\hat{S}), & \text{if } i \in \text{Revise}.
\end{cases}
\label{eq:scoring}
\end{equation}
Returning $S_0$ unchanged in Revise yields $s_i = 0$, collateral edits penalize $s_i$ multiplicatively, and the $80\%$ Animate gate assigns zero score to animations that non-rigidly deform parts or shift fixed fixtures. Headline scores average equally over all $N = \numTasks$ tasks under fixed denominators:
\begin{equation}
\text{Overall Score} = \frac{1}{N} \sum_{i=1}^{N} s_i(\hat{S}),
\label{eq:overall}
\end{equation}
scoring non-deliveries (\numMissingSlots/\numTotalSlots slots) as $0$. While an Animate submission with $R_{\text{motion}} = 1$ and $0.80 \le R_{\text{keep}} < 1$ scores $s_i = 100$, strict \textbf{Full-Pass} counts ($\forall j,\, c_{ij}(\hat{S}) = 1$) require every target and Keep check to pass. \Cref{app:protocol} confirms leaderboard stability across ten scoring variants (default 67-task mean, equal-weight workflow macro-average, and eight gate/coupling rules).

\begin{figure}[!t]
\centering
\includegraphics[width=0.98\textwidth]{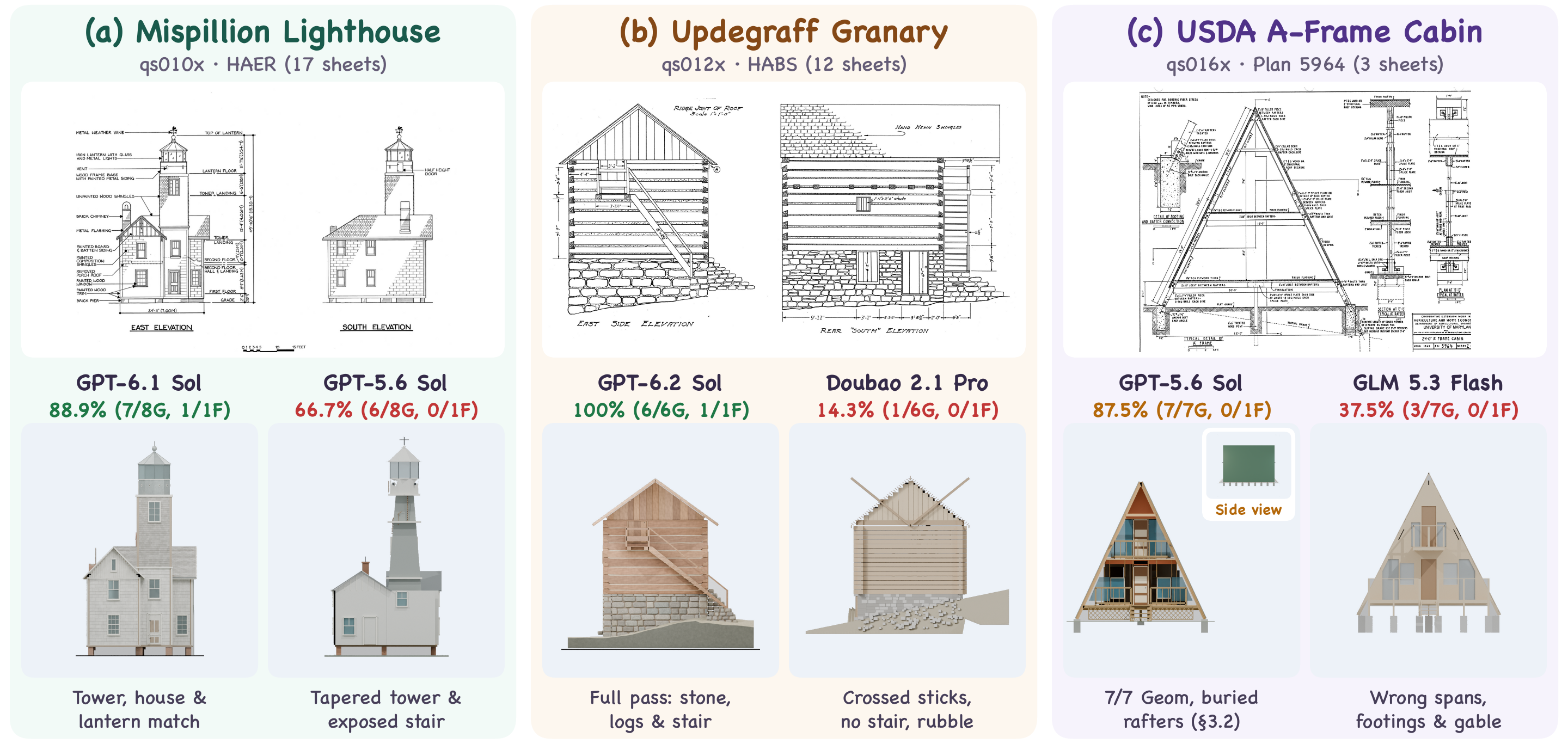}
\caption{\textbf{Measured engineering drawings (top) paired with passing/high-geometry (bottom-left) and failed (bottom-right) orthographic renders on three Build tasks.} \textbf{(a)}~\texttt{qs010x} (\emph{Mispillion Lighthouse}, HAER): GPT-6.1 Sol matches the dwelling, vertical tower, and lantern ($88.9\%$; $7/8$ Geom, $1/1$ Form), whereas GPT-5.6 Sol tapers the shaft and adds an unrequested exterior stair ($66.7\%$; $6/8$ Geom, $0/1$ Form). \textbf{(b)}~\texttt{qs012x} (\emph{Updegraff Granary}, HABS): GPT-6.2 Sol passes all checks ($100.0\%$), whereas Doubao Seed 2.1 Pro leaves intersecting beams, omits the stair, and scatters the stone base ($14.3\%$). \textbf{(c)}~\texttt{qs016x} (\emph{USDA A-Frame Cabin}, Plan~5964): GPT-5.6 Sol passes $7/7$ geometric probes ($87.5\%$) while sealing the glazed gable and burying all nine exterior rafters under an opaque slab (inset; $0/1$ Form); GLM~5.3 Flash fails both ($37.5\%$).}
\label{fig:real-cases}
\end{figure}

\subsection{Complementarity and Verifier Calibration}
\label{sec:validation}

Representative Build submissions show why part binding, geometric probing, and Dual-Ortho Form Audits are all necessary. On \texttt{qs006x} (\emph{Kelley Crossing Truss}), GPT-6.2 Sol models the entire bridge under custom object names; Blind Semantic Binding still aligns every slot so \texttt{bpy} probes verify all $28$ pins ($27.19\text{ m}$ vs.\ $27.13 \pm 0.20\text{ m}$ span), eye-bars, post angles, and deck beams alongside its Dual-Ortho Form Audit ($8/8$). Conversely, on \texttt{qs002x} (\emph{Birdwood Watertower}), GPT-6.2 Sol passes its Dual-Ortho Form Audit ($1/1$), while a horizontal slice probe catches the upper roof overshooting the drawn X-span ($18.25\text{ ft}$ vs.\ $17.125 \pm 0.60\text{ ft}$). The reverse failure occurs on \texttt{qs016x} (\Cref{fig:real-cases}c), where GPT-5.6 Sol satisfies every footprint, ridge, footing, and porch probe ($7/7$) while enclosing the rafters and glazed gable inside a solid shell ($0/1$ Form Audit), and on \texttt{qs010x}--\texttt{qs012x} (\Cref{fig:real-cases}a--b), where Form Audits catch tapered tower shafts and collapsed masonry bases. Notably, excluding all \numBuildVlmChecks Dual-Ortho Form Audits leaves the 8-model leaderboard rank order unchanged (\Cref{tab:app-sensitivity}), confirming that they expose shell defects without distorting model rankings.

\paragraph{Verifier calibration and representation invariance.}
To verify that reported failures reflect genuine scene defects rather than verifier noise or rigid representation assumptions, we combine blind human review with representation-equivalence perturbations (\Cref{tab:calibration}; full protocol in \Cref{app:protocol}). Across $40$ blind-reviewed Build Form Audits, human and VLM verdicts reach $90.0\%$ agreement ($\kappa = 0.773$); human review confirms $11/12$ ($91.7\%$) high-geometry Form-Audit failures as genuine shell defects and changes $0/40$ Full-Pass outcomes. Across $34$ delivered Blind Semantic Binding runs, slot accuracy reaches $97.1\%$ with $0/34$ binding-caused false rejects. Across nine full-pass scenes spanning all three workflows, geometry-preserving perturbations (modifier/pivot re-encodings and custom-alias renaming with restructured hierarchies) preserve $100.0\%$ full-pass invariance ($14/14$ scenes, $86/86$ checks). Only an adversarial stress test that collapses an entire dense scene under one opaque prefix degrades check accuracy ($53.1\%$), marking the limit where uniform naming erases part distinguishability.

\input{tables/tab_calibration}

%% file: tables/tab2_checks.tex
\begin{table}[!htbp]
\centering
\caption{Bind-then-Probe verification across representative tasks. Tasks with canonical identifiers resolve parts via zero-LLM Canonical Binding and fall back to Blind Semantic Binding otherwise. All quantitative measurements run deterministically in Blender~5.1 (\texttt{bpy}), paired on Build tasks with 1--2 Dual-Ortho Form Audits.}
\label{tab:checks}
\footnotesize
\setlength{\tabcolsep}{4.2pt}
\renewcommand{\arraystretch}{1.20}
\begin{tabularx}{\textwidth}{>{\raggedright\arraybackslash}p{2.30cm}>{\raggedright\arraybackslash}p{2.70cm}>{\raggedright\arraybackslash}X>{\raggedright\arraybackslash}X>{\raggedright\arraybackslash}p{2.05cm}}
\toprule
\rowcolor{tbldirect}
\textbf{Workflow \&} & & \textbf{Part Binding \& World-Space} & & \\
\rowcolor{tbldirect}
\textbf{Task} & \thdr{Reference Source} & \textbf{\texttt{bpy} Probes} & \thdr{Assertions \& Visual Audit} & \thdr{Check Split} \\
\midrule
\textbf{Build}\newline \texttt{qs006x} Kelley Crossing Truss & HAER TX-31 sheets (plan, elevation, section; $1\text{ ft}=0.3048\text{ m}$) & Blind Semantic Binding $\to$ \texttt{bbox} \& \texttt{object\_filter\_count} on depsgraph meshes & 28 pins across $27.13\text{ m}$ span ($Y=\pm2.019\text{ m}$), $3.72\text{ m}$ lens depth, $\ge 24$ eye-bars, 5 deck beams + Dual-Ortho truss audit & 7 Geom + 1 Ortho Audit \\
\addlinespace[3pt]
\textbf{Animate}\newline \texttt{a13d} Diesel Pump Timing & TM 9-705 manual scans (\S189d) + 49-part \texttt{starter.blend} & Canonical Bind (or Blind fallback) $\to$ \texttt{pair\_trajectory}, \texttt{trajectory}, \texttt{sequence\_order}, \texttt{timeline\_and\_rigid\_keep} & Bracket seats on case \& pump mounts; flywheel rotates $\ge 20^\circ$ ($24^\circ$ mark) \& coupling $\ge 40^\circ$; 6 lines connect; 7-stage order; case \& scale kept & 6 Motion + 2 Keep \\
\addlinespace[3pt]
\textbf{Animate}\newline \texttt{a08d} Apollo 17 Lunar Cameras & NASA Apollo 17 surface checklist + labeled \texttt{starter.blend} & Canonical Bind (or Blind fallback) $\to$ \texttt{pair\_trajectory}, \texttt{trajectory}, \texttt{timeline\_and\_rigid\_keep} & CDR stereo pair at $2.13 \pm 0.30\text{ m}$ ($0.30\text{--}0.65\text{ m}$ baseline); LMP/core stations at $3.35/2.13$ \& $4.57 \pm 0.35\text{ m}$; $24\text{--}30\text{ fps}$, $\ge 61$ frames & 4 Motion + 1 Keep \\
\addlinespace[3pt]
\textbf{Revise}\newline \texttt{r24a} Wapama Steam Engine & Five HAER CA-67 sheets ($12.5\text{ px/in}$ scale bar) + rigged \texttt{starter.blend} & Canonical Bind $\to$ \texttt{r24a\_metrics} (bore/envelope geometry, 72-angle crank sweep $\theta=0^\circ\dots355^\circ$, baseline diff) & LP shifted to $-51.0\text{ in}$; HP/LP bores $13/40\text{ in}$; 50-link chain clears rim; $23\text{ in}$ IP bore, bed/shaft, $30\text{ in}$ stroke \& $21/62$ ratio, non-targets kept & 8 Repair + 4 Keep \\
\bottomrule
\end{tabularx}
\end{table}

%% file: tables/tab_calibration.tex
\begin{table}[!htbp]
\centering
\caption{Verifier calibration across blind human review and representation-equivalence perturbations. \textbf{Top:} blind review of $40$ Build Dual-Ortho Form Audits (including all $12$ discordant runs with geometry $\ge 80\%$ and Form Audit $= 0$). \textbf{Middle:} audit of $34$ delivered Blind Semantic Binding runs ($18/18$ Build, $7/8$ Animate, $8/8$ Revise; excluding $2$ sampled non-deliveries). \textbf{Bottom:} representation-equivalence perturbations applied to $9$ full-pass scenes ($3$ Build, $3$ Animate, $3$ Revise) and re-evaluated end-to-end.}
\label{tab:calibration}
\footnotesize
\setlength{\tabcolsep}{5.2pt}
\renewcommand{\arraystretch}{1.18}
\begin{tabularx}{\textwidth}{l>{\raggedright\arraybackslash}Xrr}
\toprule
\rowcolor{tbldirect}
\textbf{Verifier Component} & \textbf{Calibration Metric} & \textbf{Count} & \textbf{Value} \\
\midrule
\textbf{Dual-Ortho Form Audit} & Human--VLM agreement & $36 / 40$ & \textbf{90.0\%} \\
\quad ($n = 40$ blind Build samples) & Cohen's $\kappa$ & $40$ & \textbf{0.773} \\
 & Confusion (TP / TN / FP / FN) & $11 / 25 / 3 / 1$ & --- \\
 & Confirmed defects in discordant group (Geom $\ge 80\%$, VLM $= 0$) & $11 / 12$ & \textbf{91.7\%} \\
 & Full-Pass status changes after human correction & $0 / 40$ & \textbf{0.0\%} \\
\midrule
\textbf{Blind Semantic Binding} & Overall slot-binding accuracy & $33 / 34$ & \textbf{97.1\%} \\
\quad ($n = 34$ delivered runs) & Binding-caused false rejects (correct part failed via misbind) & $0 / 34$ & \textbf{0.0\%} \\
\midrule
\textbf{Equivalence Perturbation} & Topology, modifier \& local-pivot shift ($9$ tasks; $54$ checks) & $9 / 9$ Full-Pass & \textbf{100.0\%} \\
\quad ($9$ verified full-pass scenes) & Custom-alias renaming \& hierarchy shift ($5$ tasks; $32$ checks) & $5 / 5$ Full-Pass & \textbf{100.0\%} \\
 & Adversarial uniform-prefix opaque rename (stress test, $5$ tasks) & $17 / 32$ checks & $53.1\%$ \\
\bottomrule
\end{tabularx}
\end{table}

%% file: sections/4_experiments.tex
\section{Experiments}
\label{sec:experiments}

We evaluate \numModels frontier models across all \numTasks tasks (\numTotalSlots runs) within fixed coding-agent harnesses. \textbf{GPT-6.2 Sol}, \textbf{GPT-6.1 Sol}, and \textbf{GPT-5.6 Sol} run in OpenAI Codex CLI (\texttt{reasoning.effort=high}), while \textbf{Kimi K3.1 Pro}, \textbf{Kimi K3}, \textbf{DeepSeek V4.1 Flash}, \textbf{Doubao Seed 2.1 Pro}, and \textbf{GLM 5.3 Flash} run in Claude Code with extended thinking enabled. Every run executes single-attempt (\texttt{pass@1}) in headless CPU Blender~5.1 ($4$ CPU threads, $0$ GPUs, $4$-hour timeout) with standard Python scientific and PDF utilities, and is scored by the Bind-then-Probe verifier (\Cref{sec:protocol}). Across \numTotalSlots runs, \numDeliveredSlots deliver valid \texttt{final.blend} files; the \numMissingSlots non-deliveries ($2$ on DeepSeek V4.1 Flash, $3$ on GLM~5.3 Flash) score $0.0$ under fixed-denominator reporting.

\input{tables/tab3_leaderboard}

\subsection{Headline Results, Generational Scaling, and Full-Pass Delivery}

\begin{figure}[!htbp]
\centering
\includegraphics[width=0.99\textwidth]{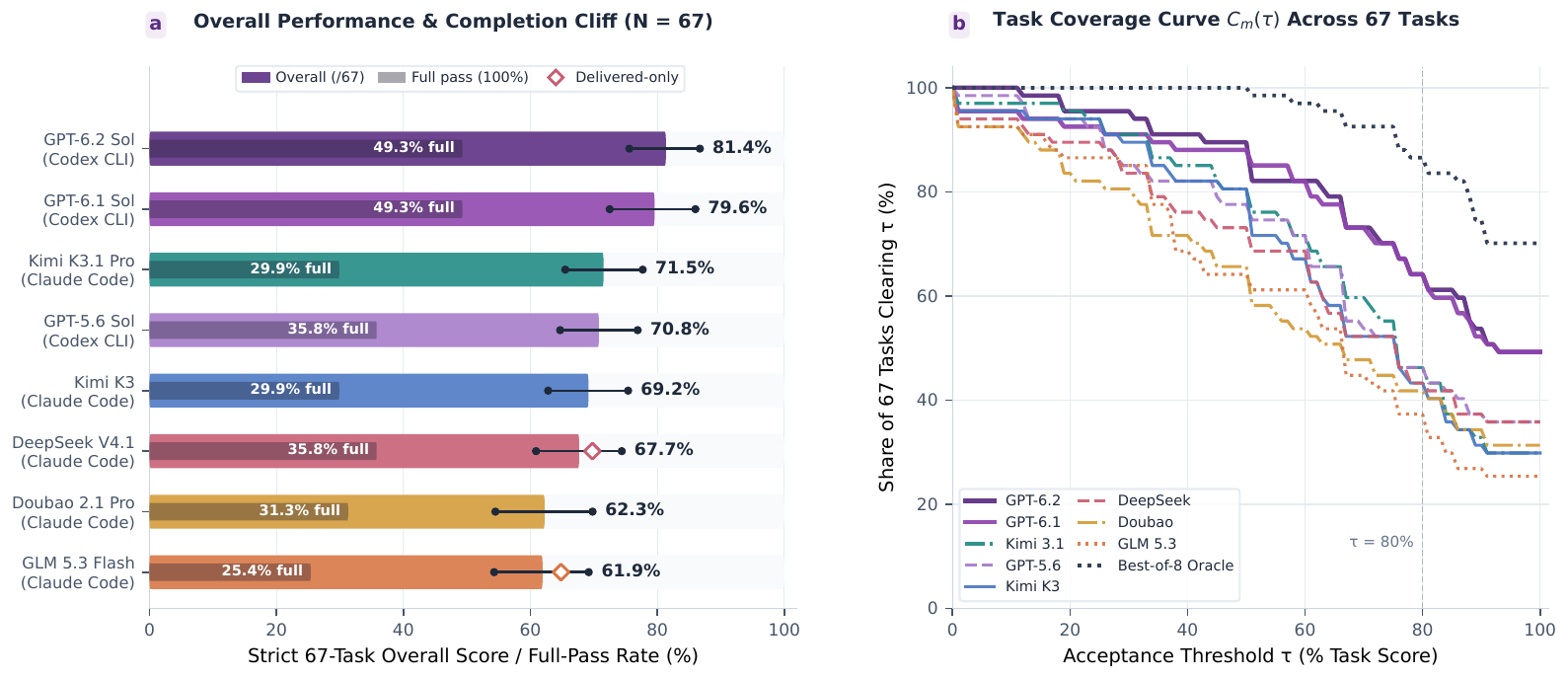}
\caption{\textbf{Aggregate performance and full-pass coverage across \numTasks tasks (\numTotalSlots runs).} \textbf{(a)} Strict 67-task overall scores with 95\% stratified bootstrap intervals ($10{,}000$ resamples), overlaid with 100\% full-pass rates and open diamonds for delivered-only means. \textbf{(b)} Coverage curves $C_m(\tau)$ plotting the share of \numTasks tasks clearing threshold $\tau$.}
\label{fig:headline}
\end{figure}

\Cref{tab:leaderboard} and \Cref{fig:headline} reveal three clear patterns. First, overall scores span \glmOverall (GLM~5.3 Flash) to \gptSixTwoOverall (GPT-6.2 Sol), with GPT-6.1 Sol close behind at \gptSixOneOverall. Within the shared Claude Code harness, Kimi K3.1 Pro leads at \kimiProOverall, ahead of Kimi K3 (\kimiOffOverall), DeepSeek V4.1 Flash (\dpskOverall), Doubao Seed 2.1 Pro (\doubaoOverall), and GLM~5.3 Flash (\glmOverall). Paired stratified bootstrap confirms that GPT-6.2 Sol significantly outperforms third-place Kimi K3.1 Pro ($+9.82\%$, 95\% CI $[+3.77\%, +16.24\%]$), while its $+1.79\%$ edge over GPT-6.1 Sol lies within sampling uncertainty ($[-4.44\%, +8.77\%]$).

Second, performance differs across workflows: \emph{Animate scores exceed Revise across all eight models and exceed Build on seven} (the sole exception is GPT-6.1 Sol, where a single rigid-scale gate penalty lowers Animate to \gptSixOneAnimate vs.\ \gptSixOneBuild on Build; \Cref{sec:diag}). Within Codex CLI, generational gains from GPT-5.6 Sol (\gptFiveSixOverall) to GPT-6.2 Sol come mainly from spatial construction and editing, adding $+23.5$ points on Build and $+9.1$ points on Revise while maintaining leading Animate performance (\gptSixTwoAnimate).

Third, \emph{high average scores mask low full-pass delivery} (passing all specified checks; \Cref{fig:headline}b). GPT-6.2 Sol clears $\tau \ge 80\%$ on $64.2\%$ of tasks ($43/67$), but both GPT-6.2 Sol and GPT-6.1 Sol solve fewer than half completely (\gptSixTwoFullPassPct, \gptSixTwoFullPass), compared to \glmFullPassPct{}--\gptFiveSixFullPassPct across the remaining six models. Across all delivered runs, \numNearMissRuns land in the near-miss band ($75\% \le s_i < 100\%$), failing \numNearMissFails specific geometric, kinematic, or visual checks.

\subsection{Diagnostic Failure Modes Across Workflows}
\label{sec:diag}

\begin{figure}[!t]
\centering
\includegraphics[width=0.98\textwidth]{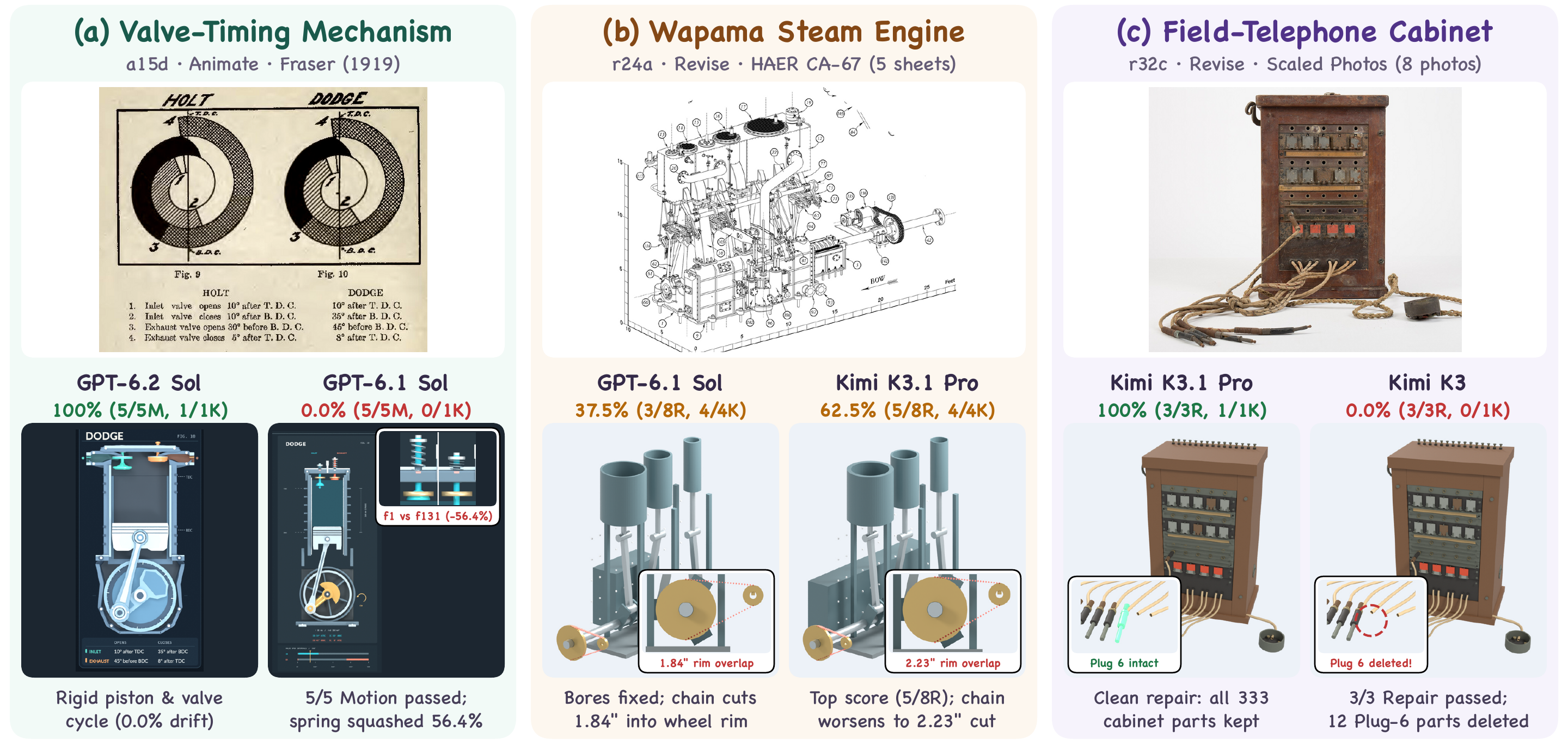}
\caption{\textbf{Real archival references (top) paired with Blender~5.1 diagnostic renders (bottom) across Animate and Revise failure modes.} \textbf{(a)}~\texttt{a15d} (\emph{Fraser Valve Timing}, Animate): GPT-6.2 Sol achieves a rigid $100\%$ pass ($0.0\%$ scale drift), whereas GPT-6.1 Sol passes all $5/5$ Motion checks but compresses the DODGE inlet spring by $56.4\%$ between frames $1$ and $131$ (inset), tripping the $80\%$ Keep gate ($0.0\%$). \textbf{(b)}~\texttt{r24a} (\emph{Wapama Marine Steam Engine}, HAER CA-67, Revise): GPT-6.1 Sol fixes cylinder bores ($37.5\%$) and Kimi K3.1 Pro leads all models ($62.5\%$, $5/8$ Repair), but both leave the drive chain cutting $1.84''$ and $2.23''$ through the solid bull-wheel rim (insets; $0/8$ models pass). \textbf{(c)}~\texttt{r32c} (\emph{Field-Telephone Cabinet}, scaled museum photos, Revise): Kimi K3.1 Pro completes all $3/3$ repairs while keeping all $333$ untouched cabinet parts intact ($100\%$, Plug~6 highlighted in green), whereas Kimi K3 passes all $3/3$ repairs but deletes all $12$ components of Plug~6 (dashed inset), dropping its score to $0.0\%$.}
\label{fig:anim-revise-cases}
\end{figure}

\begin{figure}[!htbp]
\centering
\includegraphics[width=0.99\textwidth]{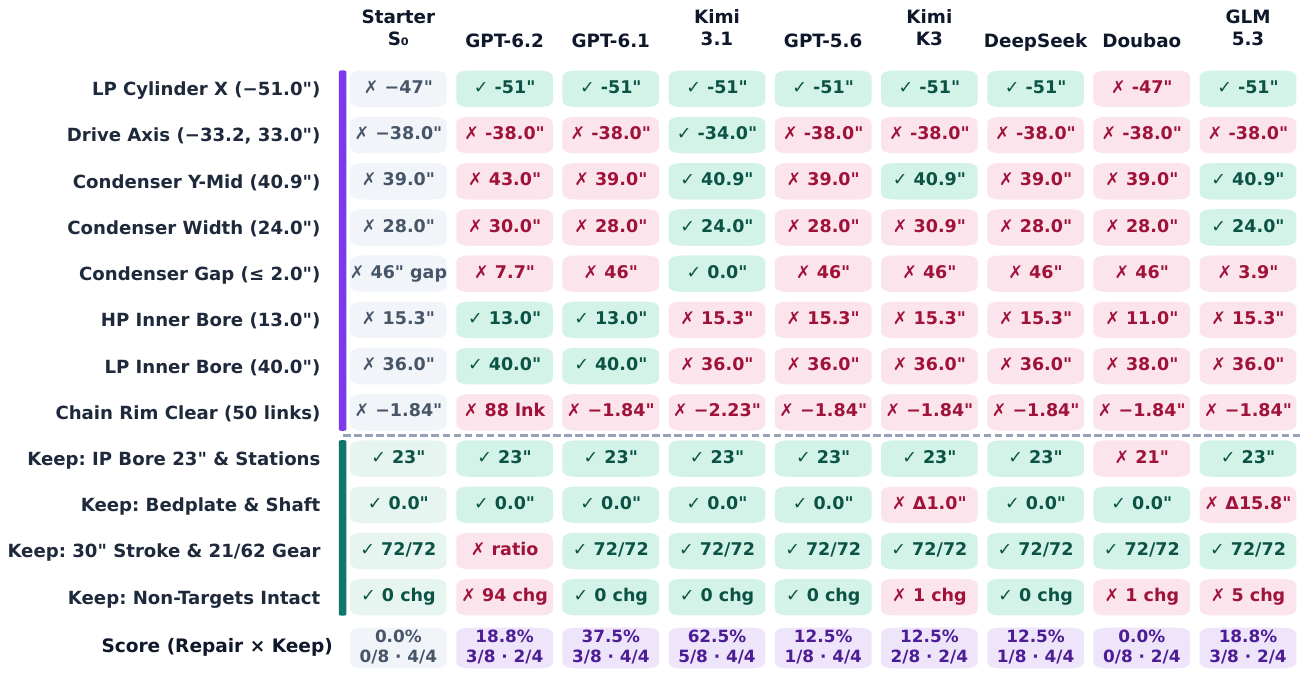}
\caption{\textbf{Itemized verification diagnostics on \texttt{r24a} (\emph{Wapama Triple-Expansion Marine Steam Engine}, 8 Repair and 4 Keep checks) across Starter $S_0$ and all eight models.} Tiles report pass/fail verdicts alongside deterministic \texttt{r24a\_metrics} measurements in inches and $72$-angle kinematic sweep results, separating routine 1D fixes from inner-bore reconstruction, scale-bar alignment, baseline preservation, and unsolved 3D chain routing ($0/8$ pass).}
\label{fig:wapama}
\end{figure}

Decomposing all \numDeliveredSlots delivered runs (\Cref{fig:workflow-diag,fig:anim-revise-cases,fig:wapama}) exposes three recurring failure patterns:

\begin{figure}[!htbp]
\centering
\includegraphics[width=0.99\textwidth]{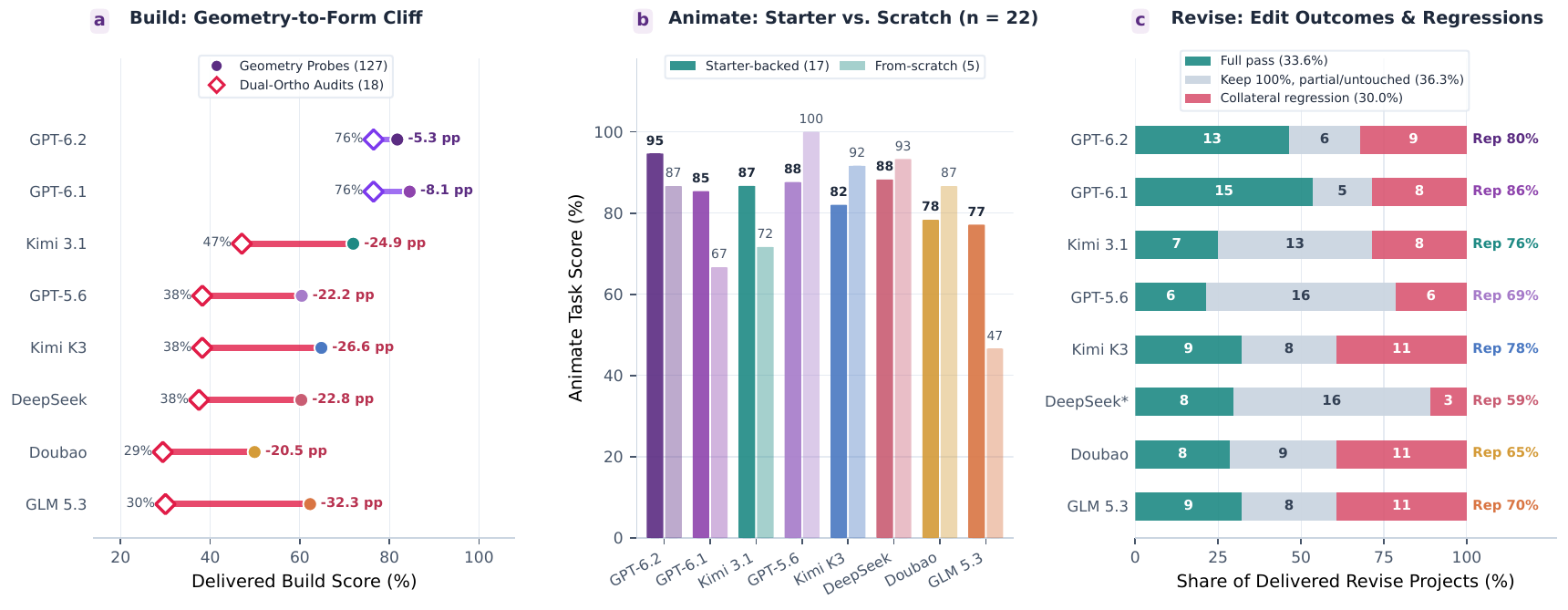}
\caption{\textbf{Workflow-level diagnostic decomposition across all eight models.} \textbf{(a)} Horizontal dumbbell drop plot comparing delivered Build geometry probes (\numBuildGeomChecks checks) against Dual-Ortho Form Audits (\numBuildVlmChecks checks), exposing a $20.5\%$ to $32.3\%$ Geometry-to-Form Cliff across six of the eight models. \textbf{(b)} Animate scores split across starter-backed procedures ($n=17$) and from-scratch mechanisms ($n=5$). \textbf{(c)} Revise outcome distribution across \numReviseDelivered delivered runs ($^*n=27$ for DeepSeek; $n=28$ otherwise), separating clean full passes (\revFullPassPct), intact partial/untouched runs ($36.3\%$), and preservation-failing revisions (\revRegPct), annotated with item-level repair rates.}
\label{fig:workflow-diag}
\end{figure}

\paragraph{1. Build: Cross-view 3D form coherence and the Geometry-to-Form Cliff.}
Comparing deterministic geometry probes (\textbf{B-Geom}, \numBuildGeomChecks checks) against Dual-Ortho Form Audits (\textbf{B-Ortho}, \numBuildVlmChecks checks) reveals a sharp divergence between dimensional accuracy and 3D structural form (\Cref{tab:leaderboard}, \Cref{fig:workflow-diag}a). While GPT-6.2 Sol and GPT-6.1 Sol remain closely aligned across both check families ($-5.3\%$ and $-8.1\%$, each passing $14/\numBuildVlmChecks$ Form Audits), the remaining six models drop by $20.5\%$ to $32.3\%$, from Doubao ($-20.5\%$) down to GLM~5.3 Flash ($-32.3\%$). Because geometric probes and Form Audits differ in check count and granularity, we also compare same-scene paired outcomes across all $133$ delivered Build runs. Among the $46$ submissions clearing $\ge 80\%$ of geometry probes, $12/46$ ($26.1\%$) fail at least one Dual-Ortho Form Audit ($11/12$ confirmed as genuine shell defects under blind human review, including $3$ of the $18$ submissions that passed $100\%$ of geometry probes); conversely, $46/61$ ($75.4\%$) submissions passing Form Audits fail at least one geometric probe. Typical failures satisfy plan-level dimensions while producing malformed 3D shells, such as burying rafters under opaque roof slabs (\texttt{qs016x}), omitting gable walls (\texttt{qs004x}), misframing bridge decks (\texttt{qs006x}), or swapping transoms for vertical windows (\texttt{qs011x}).

\paragraph{2. Animate: Non-rigid part stretching vs.\ rigid-body motion.}
Splitting Animate into its $17$ starter-backed and $5$ from-scratch tasks (\Cref{fig:workflow-diag}b) explains why overall leaders do not automatically dominate motion tasks. GPT-5.6 Sol (\gptFiveSixAnimate) and DeepSeek V4.1 Flash (\dpskAnimate) outscore GPT-6.1 Sol (\gptSixOneAnimate) because from-scratch mechanisms diverge sharply ($100\%$ and $93.3\%$ vs.\ $66.7\%$ on GPT-6.1 Sol and $46.7\%$ on GLM~5.3 Flash). The recurring failure mode is \emph{non-rigid keyframing}, where models hit target motion endpoints by stretching rigid parts. On \texttt{a15d} (\Cref{fig:anim-revise-cases}a), both GPT-6.1 Sol and GLM~5.3 Flash pass all $5/5$ Motion checks while deforming moving parts by $56.4\%$ and $25.5\%$ (vs.\ $\le 1\%$ tolerance), tripping the $80\%$ Keep gate (\Cref{eq:scoring}) and costing each model $4.55$ Animate points.

\paragraph{3. Revise: Collateral baseline edits and 3D clearance routing.}
Across \numReviseDelivered delivered Revise runs, item-level preservation (\revKeepRange) exceeds repair rates (\revRepairRange), since leaving parts untouched trivially satisfies Keep checks. Grouping projects by joint outcome (\Cref{fig:workflow-diag}c) shows \revFullPassPct clean full passes, $36.3\%$ intact partial or untouched runs, and \revRegPct (\numReviseReg{}/\numReviseDelivered) failing at least one baseline preservation check ($R_{\text{keep}} < 100\%$), with every model introducing collateral regressions on $3$ to $11$ tasks. Rather than performing surgical local edits on complex multi-hundred-object scenes, models frequently rewrite entire sub-assemblies or apply global transforms that silently corrupt intact neighbors (e.g., deleting all $12$ parts of an untouched switchboard plug on \texttt{r32c} despite passing all $3/3$ target repairs; \Cref{fig:anim-revise-cases}c).

Itemized diagnostics on the rigged Wapama marine steam engine (\texttt{r24a}; \Cref{fig:wapama}) pinpoint three concrete failure mechanisms behind Revise bottlenecks:
\begin{enumerate}
    \item \textbf{Complementary editing strengths across models.} While $7/8$ models fix the 1D low-pressure cylinder shift ($-47'' \to -51''$), deeper repairs diverge. GPT-6.2 Sol and GPT-6.1 Sol reconstruct the inner cylinder bores ($13.0''/40.0''$) while missing cross-sheet scale-bar alignment ($3/8$ repairs); conversely, Kimi K3.1 Pro leaves the bores unedited while converting the graphic scale bar accurately to pass all three condenser and sprocket alignment checks ($5/8$ repairs, top score $62.5\%$).
    \item \textbf{Collateral regressions from broad rewrites.} Half of the models ($4/8$) break untouched baseline checks during repair. GLM~5.3 Flash and Kimi K3 shift the engine bedplate, Doubao shrinks an untouched cylinder bore, and GPT-6.2 Sol rewrites the $50$-link drive chain into $88$ links while modifying $94$ non-target objects and breaking the $21/62$ bull-wheel gear ratio, halving its score from $37.5\%$ to $18.8\%$.
    \item \textbf{Unsolved 3D multi-body clearance routing.} Across all eight models, $0/8$ pass \texttt{chain\_path} (\Cref{fig:anim-revise-cases}b): six leave the lower chain cutting $1.84''$ inside the bull-wheel rim, Kimi K3.1 Pro deepens penetration to $2.23''$, and GPT-6.2 Sol's rewrite violates link-count and routing constraints. Routing multi-body assemblies around curved 3D obstacles remains unsolved even when models solve 1D/2D edits.
\end{enumerate}

\paragraph{Controlled ablation with transcribed archival facts.}
To test whether explicit text transcriptions resolve recurring failures, we ran a controlled paired ablation with \texttt{GPT-6.2 Sol} across nine tasks (three per workflow), pairing concurrent fresh raw-archive runs against runs supplemented with verifier-blind archival fact sheets (\Cref{tab:ablation}; per-task scores in \Cref{app:protocol}). Across all nine tasks, mean scores shift from $58.04\%$ to $52.23\%$ ($\Delta = -5.80\%$). Only \texttt{a23a} recovers ($33.33\% \to 100.0\%$), where explicit coordinates resolve dense survey-diagram reading. Across the remaining eight tasks, mean scores drop from $61.12\%$ to $46.26\%$ ($4$ tied, $4$ regressed): Build form defects, articulated folding, and chain collisions persist, while denser text specifications on Revise trigger broader edits that regress untouched assets. Supplying transcribed facts alone is therefore insufficient to overcome 3D spatial, kinematic, and preservation bottlenecks.

\input{tables/tab_ablation}

%% file: tables/tab3_leaderboard.tex
\begin{table}[!htbp]
\centering
\caption{Main \bench leaderboard across all \numModels models and \numTasks tasks (\numTotalSlots evaluations). Headline columns aggregate 2-decimal task scores under fixed denominators (/17, /22, /28, /67) with the \numMissingSlots non-delivered runs scored $0.0$ (95\% stratified bootstrap intervals are plotted in \Cref{fig:headline}a). $^*$Delivered-only Build means are $57.47$ ($16/17$) for DeepSeek V4.1 Flash and $58.59$ ($15/17$) for GLM~5.3 Flash; \textbf{B-Geom} (world-space geometry probes) and \textbf{B-Ortho} (Dual-Ortho Form Audits) likewise average over delivered Build tasks. \textbf{Full Pass} counts tasks passing 100\% of checks.}
\label{tab:leaderboard}
\footnotesize
\setlength{\tabcolsep}{3.5pt}
\renewcommand{\arraystretch}{1.18}
\begin{tabularx}{\textwidth}{r>{\raggedright\arraybackslash}Xlrrrrrrrc}
\toprule
\rowcolor{tbldirect}
 & & & & \textbf{Build} & \textbf{B-Geom} & \textbf{B-Ortho} & \textbf{Animate} & \textbf{Revise} & \textbf{Overall} & \textbf{Full Pass} \\
\rowcolor{tbldirect}
\thdr{\#} & \thdr{Model} & \thdr{Harness} & \thdr{Deliv.} & \textbf{(17)} & \textbf{(127)} & \textbf{(18)} & \textbf{(22)} & \textbf{(28)} & \textbf{(67)} & \textbf{(Tasks, \%)} \\
\midrule
1 & GPT-6.2 Sol & Codex CLI & \textbf{67/67} & 81.15 & 81.76 & \textbf{76.47} & \textbf{92.88} & 72.43 & \textbf{81.36} & \textbf{33/67 (49.3\%)} \\
2 & GPT-6.1 Sol & Codex CLI & \textbf{67/67} & \textbf{83.34} & \textbf{84.53} & \textbf{76.47} & 81.16 & \textbf{76.04} & 79.57 & \textbf{33/67 (49.3\%)} \\
3 & Kimi K3.1 Pro & Claude Code & \textbf{67/67} & 68.74 & 71.93 & 47.06 & 83.29 & 64.00 & 71.54 & 20/67 (29.9\%) \\
4 & GPT-5.6 Sol & Codex CLI & \textbf{67/67} & 57.70 & 60.44 & 38.24 & 90.45 & 63.34 & 70.81 & 24/67 (35.8\%) \\
5 & Kimi K3 & Claude Code & \textbf{67/67} & 61.36 & 64.82 & 38.24 & 84.24 & 62.04 & 69.16 & 20/67 (29.9\%) \\
6 & DeepSeek V4.1 Flash & Claude Code & 65/67 & 54.09$^*$ & 60.34 & 37.50 & 89.43 & 58.89 & 67.70 & 24/67 (35.8\%) \\
7 & Doubao Seed 2.1 Pro & Claude Code & \textbf{67/67} & 47.21 & 49.91 & 29.41 & 80.24 & 57.26 & 62.26 & 21/67 (31.3\%) \\
8 & GLM 5.3 Flash & Claude Code & 64/67 & 51.70$^*$ & 62.30 & 30.00 & 70.24 & 61.62 & 61.93 & 17/67 (25.4\%) \\
\bottomrule
\end{tabularx}
\end{table}

%% file: tables/tab_ablation.tex
\begin{table}[!htbp]
\centering
\caption{Controlled paired ablation on $9$ representative tasks ($3$ per workflow) under fixed \texttt{GPT-6.2 Sol} (\texttt{reasoning.effort=high}), Blender~5.1, and unmodified \bench verification. \textbf{Control} executes fresh raw-archive re-runs paired concurrently with \textbf{Treatment}, which additionally receives verifier-blind, starter-blind structured archival fact sheets with source citations (per-task breakdown in \Cref{app:protocol}).}
\label{tab:ablation}
\footnotesize
\setlength{\tabcolsep}{5.2pt}
\renewcommand{\arraystretch}{1.18}
\begin{tabularx}{\textwidth}{lrrr>{\raggedright\arraybackslash}X}
\toprule
\rowcolor{tbldirect}
\textbf{Workflow ($n$)} & \textbf{Control (Raw)} & \textbf{Treatment (+Facts)} & \textbf{Paired $\Delta$} & \textbf{Observed Recovery vs.\ Persistent Failure} \\
\midrule
Build ($3$) & 78.90\% & 71.50\% & $-7.41\%$ & 0/3 improve; 3D form \& framing defects persist \\
Animate ($3$) & 47.78\% & 61.67\% & $+13.89\%$ & \texttt{a23a} recovers $33.3\% \to 100\%$; folding/order persist \\
Revise ($3$) & 47.43\% & 23.54\% & $-23.89\%$ & 0/3 improve; chain clearance \& over-editing worsen \\
\midrule
\rowcolor{tblours}
\textbf{All 9 Tasks} & \textbf{58.04\%} & \textbf{52.23\%} & \textbf{$-5.80\%$} & \textbf{1 improved, 4 tied, 4 regressed} \\
\bottomrule
\end{tabularx}
\end{table}

%% file: sections/5_related.tex
\section{Related Work}
\label{sec:related}

\Cref{tab:comparison} positions \bench relative to prior benchmarks across state-based agent environments, programmatic 3D modeling and 4D animation, and engineering drawing reconstruction.

\input{tables/tab4_comparison}

\paragraph{Executable environments and regression-aware agent benchmarks.}
Inspecting post-execution environment state rather than surface text or action trajectories has become foundational for evaluating autonomous coding and computer-use agents. SWE-bench~\cite{jimenez2024swebench} pairs real issue reports with repository snapshots and verifies candidate patches through \texttt{FAIL\_TO\_PASS} target unit tests coupled with \texttt{PASS\_TO\_PASS} regression suites, permitting diverse code implementations provided target defects are fixed without breaking existing functionality. OSWorld~\cite{xie2024osworld} initializes reproducible desktop virtual machines and grades task completion via application-native state inspection scripts. \bench brings this state-based, regression-aware verification paradigm into continuous 3D scene engineering: starter \texttt{.blend} projects serve as structured scene snapshots, world-space \texttt{bpy} scene probes replace unit tests, and paired starter-versus-submission probes enforce an objective boundary between requested repairs and regression-free preservation.

\paragraph{Programmatic 3D modeling and visual editing benchmarks.}
Early language-driven 3D systems such as 3D-GPT~\cite{sun20233dgpt} and BlenderAlchemy~\cite{huang2024blenderalchemy} showed that foundation models can compose procedural modeling scripts or iteratively tune visual appearance from rendered feedback, paralleling agentic visual synthesis pipelines that pair executable code previews with iterative verification~\cite{li2026coco,ren2026scope,li2026videococo}. Subsequent benchmarks expanded static modeling and code-level editing. BlenderGym~\cite{gu2025blendergym} evaluates $245$ graphics editing tasks via photometric and render-space metrics, while VIGA~\cite{yin2026viga}, 3DCodeBench~\cite{gao20263dcodebench}, and 3DHarnessBench~\cite{liu20263dharnessbench} study inverse-graphics loops, arena-ranked procedural synthesis, and active camera exploration. Along the editing axis, 3DCodeEdit~\cite{wang20263dcodeedit} grades $2{,}592$ procedural Blender edits via VLM render checklists, and BlenderFORGE~\cite{guo2026blenderforge} and BlenderFaceBench~\cite{zhao2026blenderface} examine sandbox edit rewards and fine-grained facial reconstruction.

\paragraph{4D dynamic worlds and native scene-state benchmarks.}
A newer wave of benchmarks evaluates temporal dynamics and direct scene-state verification. BVB~\cite{tang2026bvb}, PhysCodeGym~\cite{shao2026physcodegym}, and VibePrevisBench~\cite{chen2026vibeprevis} evaluate video-to-scene reconstruction, physical dynamics, and previz layout. ExeWorldBench~\cite{peng2026exeworld} benchmarks executable 3D mechanisms and multi-stage systems, while ReWorldBench~\cite{wang2026reworld} evaluates code-based Blender reconstruction and instruction-guided editing of indoor and outdoor scenes. Closest to our native project deliverable, BlenderWorld~\cite{fang2026blenderworld} evaluates $223$ creation and editing tasks by combining multi-view VLM holistic ratings with agentic scene summaries, and Code4Scene~\cite{ye2026code4scene} checks Unreal Engine scene construction and reference-image edits on native engine states while flagging unintended side effects. \bench complements these efforts by anchoring dimensions, kinematics, and revision scope in independent engineering records (measured drawings, technical manuals, and patents), pairing Bind-then-Probe \texttt{bpy} checks with Dual-Ortho Form Audits, kinematic crank sweeps, and explicit preservation gates.

\paragraph{Engineering drawings, CAD reconstruction, and articulated mechanisms.}
A parallel literature maps technical drawings or visual inputs into parametric CAD programs and articulated assets. BlenderLLM~\cite{du2024blenderllm} trains self-improving models for CAD script generation, while Articulate-Anything~\cite{le2025articulate} infers articulated joint mobility from visual inputs. On engineering plans, CivilCADBench~\cite{zheng2026civilcadbench} evaluates comprehension and 2D CAD layer reconstruction over multi-sheet civil drawing sets, and DrawScore~\cite{chen2026drawscore} introduces projected orthographic curve metrics to grade single-part CAD solids on small manufacturing features. Whereas CAD benchmarks focus on single-part solids or 2D drawing layers, \bench evaluates multi-hundred-object Blender projects (spanning lenticular bridges, timber framing, mechanical maintenance, lunar camera schedules, and $690$-object collection rooms) where cross-view 3D coherence, driven kinematics, and non-destructive preservation must hold simultaneously.

%% file: tables/tab4_comparison.tex
\begin{table}[!htbp]
\centering
\caption{Comparison of \bench with representative 3D modeling, CAD, animation, and scene-editing benchmarks (\cmark\ supported, \pmark\ partial, \xmark\ absent). \emph{Tech.\ Specs}: quantitative tolerances grounded in engineering drawings or manuals; \emph{3D Scene}: multi-object 3D engine assemblies; \emph{Reg.\ Probes}: paired programmatic checks separating target edits from untouched-part preservation against a starter scene $S_0$.}
\label{tab:comparison}
\footnotesize
\setlength{\tabcolsep}{2.7pt}
\renewcommand{\arraystretch}{1.14}
\begin{tabularx}{\textwidth}{llccccc>{\raggedright\arraybackslash}X}
\toprule
\rowcolor{tbldirect}
 & & \textbf{Tech.} & \textbf{3D} & \textbf{Starter} & \textbf{Driven} & \textbf{Reg.} & \\
\rowcolor{tbldirect}
\thdr{Benchmark} & \thdr{Primary Inputs} & \textbf{Specs} & \textbf{Scene} & \textbf{Proj.} & \textbf{4D} & \textbf{Probes} & \thdr{Verification Signal} \\
\midrule
3D-GPT~\cite{sun20233dgpt} & Text prompts & \xmark & \cmark & \xmark & \xmark & \xmark & CLIP similarity on renders \\
BlenderGym~\cite{gu2025blendergym} & Render pairs + code & \xmark & \cmark & \cmark & \xmark & \xmark & Photometric render distance \\
3DCodeBench~\cite{gao20263dcodebench} & Text + ref.\ images & \xmark & \pmark & \xmark & \xmark & \xmark & Pairwise human arena \\
BVB~\cite{tang2026bvb} & Real-world videos & \xmark & \cmark & \xmark & \cmark & \xmark & Video VQA + latent similarity \\
3DCodeEdit~\cite{wang20263dcodeedit} & Edit prompts + code & \xmark & \pmark & \cmark & \xmark & \xmark & VLM checklists on renders \\
DrawScore~\cite{chen2026drawscore} & Engineering drawings & \cmark & \xmark & \xmark & \xmark & \xmark & Projected 2D CAD curves \\
CivilCADBench~\cite{zheng2026civilcadbench} & Multi-sheet CAD plans & \cmark & \xmark & \pmark & \xmark & \xmark & 2D CAD entity \& constraints \\
ExeWorldBench~\cite{peng2026exeworld} & Demos + physical specs & \pmark & \cmark & \xmark & \cmark & \xmark & Executable mechanism checks \\
ReWorldBench~\cite{wang2026reworld} & Ref.\ images + prompts & \xmark & \cmark & \cmark & \xmark & \pmark & Layout, visual \& edit checks \\
BlenderWorld~\cite{fang2026blenderworld} & Text, images, video, specs & \pmark & \cmark & \cmark & \pmark & \xmark & VLM rubrics + scene probes \\
Code4Scene~\cite{ye2026code4scene} & Text / ref.\ images & \xmark & \cmark & \cmark & \xmark & \pmark & Scene state \& edit diffs \\
\midrule
\rowcolor{tblours}
\textbf{\bench (Ours)} & \textbf{Drawings, manuals, patents} & \cmark & \cmark & \cmark & \cmark & \cmark & \textbf{Bind-then-Probe + Form Audits} \\
\bottomrule
\end{tabularx}
\end{table}

%% file: sections/6_conclusion.tex
\section{Conclusion}
\label{sec:conclusion}

We introduced \bench, a benchmark grounded in real engineering practice for end-to-end 3D construction, driven animation, and scene repair in Blender. Spanning \textbf{Build}, \textbf{Animate}, and \textbf{Revise}, its \numTasks tasks draw on \numArchivalDocs technical reference sets (\numRefDocs sheets across measured drawings, technical manuals, and patents) alongside \numStarterTasks baseline-calibrated starter scenes. To verify open-ended scenes accurately across modeling styles, our \textbf{Bind-then-Probe} verifier decouples zero-scoring semantic part alignment from \numOpChecks deterministic \texttt{bpy} probes and \numVlmChecks \textbf{Dual-Ortho Form Audits}. Across \numModels frontier models, GPT-6.2 Sol leads at \gptSixTwoOverallShort, but even the strongest models solve fewer than half of the tasks completely (\gptSixTwoFullPassPct). Failure and ablation analyses trace this gap to malformed 3D shells, non-rigid part stretching, unsolved 3D clearance routing, and collateral baseline edits rather than visual reading alone, offering a diagnostic testbed for reliable 3D engineering agents.

\paragraph{Limitations.}
\bench targets verifiable geometric, kinematic, and structural specifications rather than subjective shading, lighting aesthetics, or organic sculpting. Models run single-attempt (\texttt{pass@1}) within fixed coding-agent harnesses (\texttt{Codex CLI} for GPT models; \texttt{Claude Code} for the remaining five), so cross-family comparisons reflect integrated model--harness performance alongside controlled five-model comparisons within \texttt{Claude Code}. Finally, fallback binding (\agentRunsPct of delivered runs) and Dual-Ortho Form Audits ($3.6\%$ of checks) use a single VLM (\texttt{GPT-6.1 Sol}) and degrade under adversarial uniform-prefix anonymization in dense $>120$-object scenes (\Cref{tab:calibration}). In practice, however, $96.4\%$ of checks run deterministically in \texttt{bpy}, blind human review confirms $0/34$ binding false rejects and $90.0\%$ Form-Audit agreement, and removing all \numVlmChecks Form Audits leaves the eight-model rank order unchanged (\Cref{tab:app-sensitivity}).

%% file: sections/A_appendix.tex
\section{Probe Library, Runtime Environment, and Sensitivity Analysis}
\label{app:protocol}

\paragraph{Deterministic scene-probe taxonomy.}
Across all \numTasks task specifications (\numChecks total checks), \numOpChecks checks ($96.4\%$) execute deterministically inside headless Blender~5.1 via $30$ reusable world-space geometric, kinematic, and differential probes, complemented by \numVlmChecks Dual-Ortho Form Audits ($1$--$2$ per Build task). The deterministic probe library spans four functional groups:
{\emergencystretch=3em
\begin{enumerate}
    \item \textbf{Envelope and section probes}: \texttt{\hyphenchar\font=-1 bbox}, \texttt{slice\_bbox}, \texttt{slice\_clusters}, \texttt{column\_slice\_clusters}, \texttt{levels\_z}, and \texttt{point\_probes} query world-space vertices over Blender's dependency graph to verify footprint spans, elevation tiers, member gauges, and pier/column stations.
    \item \textbf{Curvilinear and opening probes}: \texttt{cyl\_axis}, \texttt{radial\_sections}, \texttt{profile\_curve}, \texttt{ray\_openings}, and \texttt{object\_filter\_count} measure cylinder bores, tapered masonry shaft diameters across height slices, curved roof profiles, through-wall opening clearances, and part counts.
    \item \textbf{Trajectory and driven-rig probes}: \texttt{trajectory}, \texttt{pair\_relation}, \texttt{pair\_trajectory}, and \texttt{sequence\_order} (plus mechanism probes such as \texttt{r24a\_metrics} and \texttt{a01b\_*}) step timeline frames or inject angular sweeps ($\theta \in \{0^\circ, 5^\circ, \dots, 355^\circ\}$ in \texttt{r24a}) to verify assembly seating, clearances, causal stage order, piston strokes, and gear ratios.
    \item \textbf{Baseline-preservation and rigid-timeline probes}: \texttt{starter\_diff} (and non-target comparators in \texttt{r24a\_metrics}) compare $\hat{S}$ against $S_0$ across non-target objects to detect deleted parts or bounding shifts, while \texttt{timeline\_and\_rigid\_keep} verifies playback frame windows and rigid-body scale stability across animation frames.
\end{enumerate}\par}

\paragraph{Execution environment and non-deliveries.}
All \numTotalSlots agent evaluations enforce a uniform headless CPU Blender~5.1 resource budget ($4$ CPU threads, $0$ GPUs, single-attempt \texttt{pass@1}, $4$-hour wall-clock timeout) with read-only reference mounts and Python/\texttt{bpy}, NumPy, SciPy, Pillow, and \texttt{poppler-\allowbreak utils}. During evaluation, \numFastRuns of \numDeliveredSlots delivered runs (\fastRunsPct) execute entirely via zero-LLM Canonical Binding, while the remaining \numAgentRuns runs (\agentRunsPct) invoke \texttt{GPT-6.1 Sol} (\texttt{reasoning.\allowbreak effort=\allowbreak medium}) for Blind Semantic Binding and Dual-Ortho Form Audits ($900\times 900$ orthographic renders under standardized studio lighting). Five runs terminate without producing a \texttt{final.\allowbreak blend} deliverable (two on DeepSeek V4.1 Flash: \texttt{qs014x}, \texttt{r26b}; three on GLM~5.3 Flash: \texttt{qs011x}, \texttt{qs017x}, \texttt{a10a}) and receive $0.0\%$ under fixed-denominator All-Task scoring. Stratified 95\% confidence intervals in \Cref{fig:headline}a and \Cref{sec:experiments} resample tasks within each workflow ($10{,}000$ draws, NumPy \texttt{default\_rng(2026)}, $2.5$th/$97.5$th percentiles).

\paragraph{Blind human calibration and equivalence-perturbation protocol.}
To audit Dual-Ortho Form Audits and Blind Semantic Binding without confirmation bias (\Cref{tab:calibration}), we stratified $40$ Build Form Audits (all $12$ discordant submissions clearing $\ge 80\%$ of geometry probes while failing Form Audit, plus $28$ stratified pass/fail Build samples) and $36$ Blind Semantic Binding runs ($18$ Build, $9$ Animate, $9$ Revise; $2$ sampled non-deliveries leave $34$ delivered binding audits). Annotators saw only the reference sheets, task prompt, rendered orthographic views (for Form Audits), or scene inventory and bound JSON slots (for binding), strictly blind to model identity, VLM verdicts, and rationales. All four Form-Audit disagreements ($3$ VLM false passes on \texttt{qs001x}, \texttt{qs003x}, \texttt{qs007x}; $1$ framing-induced false reject on \texttt{qs006x}) occurred on submissions with $57.1\%$--$85.7\%$ geometry pass rates, so human correction alters the Full-Pass status of $0/40$ ($0.0\%$) runs. For representation-equivalence calibration, we took $9$ verified full-pass scenes ($3$ Build: \texttt{qs006x}, \texttt{qs012x}, \texttt{qs014x}; $3$ Animate: \texttt{a15d}, \texttt{a03a}, \texttt{a08d}; $3$ Revise: \texttt{r08a}, \texttt{r14b}, \texttt{r30a}) and ran three geometry-preserving perturbations end-to-end through the unmodified verifier. First, adding non-destructive \texttt{TRIANGULATE} modifiers to all $3{,}264$ meshes across all $9$ scenes plus inverse local origin/vertex shifts on all $1{,}988$ static from-scratch meshes preserved $9/9$ full passes ($54/54$ checks). Second, custom-alias renaming of every object and mesh datablock ($2{,}124$ meshes across all $5$ from-scratch tasks), relocating parts to a new collection, and re-parenting top-level static meshes under a new root empty preserved $5/5$ full passes ($32/32$ checks). Third, an adversarial uniform-prefix stress test (\texttt{EquivObj\_001..N}) on those $5$ tasks yielded $17/32$ checks ($53.1\%$), marking the $>120$-object uniform-prefix limit.

\paragraph{Controlled archival-fact ablation details.}
For the controlled $18$-run paired ablation in \Cref{tab:ablation}, structured archival fact sheets (\texttt{archival\_facts.md}) were transcribed strictly from each task's raw PNG reference sheets in an isolated directory with no access to verifier checks or \texttt{starter.blend}, and audited to contain zero Blender/\texttt{bpy} hints, tolerance bands, or fault locations. To eliminate temporal or host confounding, both Control and Treatment executed concurrently as fresh independent \texttt{pass@1} runs on the same headless Blender~5.1 host (\texttt{GPT-6.2 Sol}, \texttt{reasoning.\allowbreak effort=\allowbreak high}, $4$ CPU threads; Control scores therefore reflect independent single-attempt sampling relative to the main leaderboard runs in \Cref{app:per-task}). Per-task paired scores (Control $\to$ Treatment): \textbf{Build} \texttt{qs016x} ($87.50\% \to 87.50\%$, $7/8 \to 7/8$), \texttt{qs017x} ($71.43\% \to 71.43\%$, $5/7 \to 5/7$), \texttt{qs011x} ($77.78\% \to 55.56\%$, $7/9 \to 5/9$); \textbf{Animate} \texttt{a23a} ($33.33\% \to 100.00\%$, $2/4 \to 4/4$), \texttt{a30b} ($50.00\% \to 25.00\%$, $3/5 \to 2/5$), \texttt{a01b} ($60.00\% \to 60.00\%$, $7/11 \to 7/11$); \textbf{Revise} \texttt{r24a} ($15.62\% \to 15.62\%$, $6/12 \to 6/12$), \texttt{r26b} ($60.00\% \to 30.00\%$, $7/9 \to 5/9$), \texttt{r14a} ($66.67\% \to 25.00\%$, $6/7 \to 4/7$).

\paragraph{Worked verification example (\texttt{a15d}).}
Task \texttt{a15d} (\emph{Fraser named-engine valve timing}, Animate, $S_0 = \varnothing$) declares five part slots (\texttt{dodge\_\allowbreak piston}, \texttt{dodge\_\allowbreak inlet}, \texttt{dodge\_\allowbreak exhaust}, \texttt{white\_\allowbreak piston}, \texttt{fwd\_\allowbreak piston}). Verification runs five \texttt{Motion} trajectory checks (e.g., \texttt{dodge\_\allowbreak piston\_\allowbreak stroke} sampling $73$ frames to verify \texttt{span\_y} $\in [0.152, 0.168]$, \texttt{span\_x}, \texttt{span\_z} $\le 0.008$, and \texttt{total\_\allowbreak disp} $\le 0.005$) alongside one \texttt{Keep} check (\texttt{timeline\_\allowbreak and\_\allowbreak rigid\_\allowbreak keep} requiring \texttt{fps} $\in [23.5, 30.5]$, \texttt{frame\_\allowbreak count} $\ge 360$, and \texttt{max\_\allowbreak scale\_\allowbreak err} $\le 0.01$). On GPT-6.2 Sol's submission, Blind Semantic Binding maps all five meshes, all five \texttt{Motion} checks pass ($R_{\text{motion}} = 1.0$), and \texttt{max\_\allowbreak scale\_\allowbreak err = 0.0} passes \texttt{Keep} ($R_{\text{keep}} = 1.0 \Rightarrow s_i = 100.0\%$). On GPT-6.1 Sol's submission, all five \texttt{Motion} checks pass ($R_{\text{motion}} = 1.0$), but non-rigid scaling reaches \texttt{max\_\allowbreak scale\_\allowbreak err = 0.5641} ($> 0.01$), giving $R_{\text{keep}} = 0.0 < 0.80$ and $s_i = 0.0\%$ under \Cref{eq:scoring}.

\paragraph{Scoring sensitivity.}
\Cref{tab:app-sensitivity} tests leaderboard stability across ten aggregation and gating formulations: equal-weight workflow macro-averaging ($\frac{1}{3}\bar{s}_{\text{Build}} + \frac{1}{3}\bar{s}_{\text{Animate}} + \frac{1}{3}\bar{s}_{\text{Revise}}$), geometry-only Build scoring (excluding all \numBuildVlmChecks Dual-Ortho Form Audits), additive and un-penalized Revise rules, strict $100\%$ Revise preservation gating, and Animate Keep thresholds $\tau_{\text{keep}} \in \{70\%, 80\%, 90\%, 100\%\}$ plus un-gated motion. Top-two ordering (GPT-6.2 Sol $>$ GPT-6.1 Sol) holds across $10/10$ formulations. Moreover, the complete eight-model unrounded rank order holds across $7/10$ formulations (with Kimi K3.1 Pro at $77.883\%$ vs.\ GPT-5.6 Sol at $77.880\%$ under Revise additive coupling before two-decimal rounding), shifting locally only when preservation penalties are removed entirely or hardened to zero-tolerance ($R_{\text{keep}} = 1$).

\section{Complete Per-Task Results}
\label{app:per-task}

\Cref{tab:app-sensitivity,tab:app-build,tab:app-animate,tab:app-revise} report scoring sensitivity across ten aggregation variants and complete per-task scores across Build (\numBuildTasks tasks), Animate (\numAnimateTasks tasks), and Revise (\numReviseTasks tasks) across all eight evaluated models. Daggers ($^\dagger$) denote non-delivered runs scored $0.0\%$.

\input{tables/tab_appendix_tasks}

%% file: tables/tab_appendix_tasks.tex
\begin{table}[!htbp]
\centering
\caption{Aggregation and gate sensitivity analysis across all \numTotalSlots runs (All-Task Overall \% over 67 tasks). Top-2 ordering (GPT-6.2 Sol $>$ GPT-6.1 Sol) is 100\% invariant across all ten formulations, and full 8-model unrounded rank order is preserved across seven of ten (under Revise additive coupling, Kimi K3.1 Pro edges out GPT-5.6 Sol at $77.883\%$ vs.\ $77.880\%$ before two-decimal rounding), shifting locally only under un-penalized Revise repair, strict 100\% Revise keep-gating, or un-gated Animate motion.}
\label{tab:app-sensitivity}
\footnotesize
\setlength{\tabcolsep}{3.6pt}
\renewcommand{\arraystretch}{1.16}
\begin{tabularx}{\textwidth}{>{\raggedright\arraybackslash}Xrrrrrrrr}
\toprule
\rowcolor{tbldirect}
\textbf{Scoring Variant} & \textbf{GPT-6.2} & \textbf{GPT-6.1} & \textbf{Kimi 3.1} & \textbf{GPT-5.6} & \textbf{Kimi K3} & \textbf{DeepSeek} & \textbf{Doubao} & \textbf{GLM 5.3} \\
\midrule
Default protocol (Eqs.~\ref{eq:scoring}--\ref{eq:overall}, 67-task mean) & \textbf{81.36} & 79.57 & 71.54 & 70.81 & 69.16 & 67.70 & 62.26 & 61.93 \\
Workflow-macro average ($\frac{1}{3}$ Build + $\frac{1}{3}$ Animate + $\frac{1}{3}$ Revise) & \textbf{82.15} & 80.18 & 72.01 & 70.50 & 69.22 & 67.47 & 61.57 & 61.19 \\
Build geometry-only (exclude 18 Dual-Ortho Form Audits) & \textbf{81.51} & 79.87 & 72.35 & 71.51 & 70.04 & 68.39 & 62.94 & 62.76 \\
Revise additive coupling: $\frac{1}{2}(R_{\text{repair}} + R_{\text{keep}})$ & \textbf{86.31} & 84.15 & 77.88 & 77.88 & 76.10 & 75.00 & 69.21 & 68.78 \\
Revise target-only: $R_{\text{repair}}$ (no keep penalty) & \textbf{85.83} & 84.68 & 76.03 & 73.11 & 76.26 & 68.86 & 66.51 & 66.43 \\
Revise strict preservation gate: $R_{\text{repair}} \cdot \mathbb{I}[R_{\text{keep}}=1]$ & \textbf{76.20} & 75.02 & 68.89 & 66.85 & 63.25 & 66.29 & 58.65 & 56.41 \\
Animate relaxed preservation gate ($\tau_{\text{keep}} = 70\%$) & \textbf{81.36} & 79.57 & 71.54 & 70.81 & 69.16 & 67.70 & 62.26 & 61.93 \\
Animate stricter preservation gate ($\tau_{\text{keep}} = 90\%$) & \textbf{81.36} & 79.57 & 71.54 & 70.81 & 69.16 & 67.70 & 62.26 & 61.93 \\
Animate exact preservation gate ($\tau_{\text{keep}} = 100\%$) & \textbf{81.36} & 79.57 & 71.54 & 70.81 & 69.16 & 67.70 & 62.26 & 61.93 \\
Animate un-gated motion score ($R_{\text{motion}}$ only) & \textbf{81.36} & 81.06 & 71.54 & 70.81 & 69.16 & 67.70 & 62.26 & 63.43 \\
\bottomrule
\end{tabularx}
\end{table}

\begin{table}[!htbp]
\centering
\caption{Per-task scores (\%) across all 17 Build tasks. Daggers ($^\dagger$) mark non-delivered runs scored $0.0\%$.}
\label{tab:app-build}
\footnotesize
\setlength{\tabcolsep}{4.0pt}
\renewcommand{\arraystretch}{1.08}
\begin{tabularx}{\textwidth}{l*{8}{>{\raggedleft\arraybackslash}X}}
\toprule
\rowcolor{tbldirect}
\textbf{Task ID} & \textbf{GPT-6.2} & \textbf{GPT-6.1} & \textbf{Kimi 3.1} & \textbf{GPT-5.6} & \textbf{Kimi K3} & \textbf{DeepSeek} & \textbf{Doubao} & \textbf{GLM 5.3} \\
\midrule
\texttt{qs001x} & 92.3 & 92.3 & \textbf{100.0} & 69.2 & 76.9 & \textbf{100.0} & 30.8 & 61.5 \\
\texttt{qs002x} & \textbf{87.5} & \textbf{87.5} & 37.5 & 25.0 & 25.0 & 25.0 & 50.0 & 62.5 \\
\texttt{qs003x} & \textbf{90.0} & 70.0 & 70.0 & 80.0 & 50.0 & 60.0 & 50.0 & 80.0 \\
\texttt{qs004x} & \textbf{90.9} & 81.8 & 45.5 & 27.3 & 63.6 & 63.6 & 18.2 & \textbf{90.9} \\
\texttt{qs005x} & 77.8 & \textbf{88.9} & 66.7 & 66.7 & \textbf{88.9} & 33.3 & 33.3 & 66.7 \\
\texttt{qs006x} & \textbf{100.0} & \textbf{100.0} & 75.0 & \textbf{100.0} & \textbf{100.0} & \textbf{100.0} & 75.0 & 75.0 \\
\texttt{qs007x} & \textbf{75.0} & 62.5 & 62.5 & 12.5 & 62.5 & 62.5 & 12.5 & 50.0 \\
\texttt{qs008x} & 77.8 & 77.8 & \textbf{88.9} & 44.4 & \textbf{88.9} & 44.4 & 55.6 & 33.3 \\
\texttt{qs010x} & \textbf{88.9} & \textbf{88.9} & 44.4 & 66.7 & 77.8 & 77.8 & 66.7 & 66.7 \\
\texttt{qs011x} & 66.7 & \textbf{77.8} & 55.6 & 44.4 & 33.3 & \textbf{77.8} & 44.4 & 0.0$^\dagger$ \\
\texttt{qs012x} & \textbf{100.0} & 71.4 & 57.1 & 28.6 & 28.6 & 28.6 & 14.3 & 28.6 \\
\texttt{qs013x} & 87.5 & \textbf{100.0} & \textbf{100.0} & 25.0 & 37.5 & 75.0 & 25.0 & 62.5 \\
\texttt{qs014x} & 66.7 & \textbf{100.0} & 83.3 & \textbf{100.0} & 83.3 & 0.0$^\dagger$ & \textbf{100.0} & 83.3 \\
\texttt{qs015x} & 85.7 & 85.7 & \textbf{100.0} & 71.4 & 57.1 & 28.6 & 71.4 & 42.9 \\
\texttt{qs016x} & 62.5 & 75.0 & 75.0 & \textbf{87.5} & 50.0 & 62.5 & 50.0 & 37.5 \\
\texttt{qs017x} & 42.9 & \textbf{57.1} & \textbf{57.1} & \textbf{57.1} & \textbf{57.1} & 42.9 & 42.9 & 0.0$^\dagger$ \\
\texttt{qs018x} & 87.5 & \textbf{100.0} & 50.0 & 75.0 & 62.5 & 37.5 & 62.5 & 37.5 \\
\bottomrule
\end{tabularx}
\end{table}

\begin{table}[!htbp]
\centering
\caption{Per-task scores (\%) across all 22 Animate tasks (17 starter-backed, 5 from-scratch: \texttt{a03a, a10a, a15a, a15d, a23a}). Daggers ($^\dagger$) mark non-delivered runs ($0.0\%$).}
\label{tab:app-animate}
\footnotesize
\setlength{\tabcolsep}{4.0pt}
\renewcommand{\arraystretch}{1.08}
\begin{tabularx}{\textwidth}{l*{8}{>{\raggedleft\arraybackslash}X}}
\toprule
\rowcolor{tbldirect}
\textbf{Task ID} & \textbf{GPT-6.2} & \textbf{GPT-6.1} & \textbf{Kimi 3.1} & \textbf{GPT-5.6} & \textbf{Kimi K3} & \textbf{DeepSeek} & \textbf{Doubao} & \textbf{GLM 5.3} \\
\midrule
\texttt{a01b} & 80.0 & \textbf{100.0} & 90.0 & 90.0 & 90.0 & 90.0 & 90.0 & 70.0 \\
\texttt{a02b} & \textbf{100.0} & \textbf{100.0} & \textbf{100.0} & \textbf{100.0} & \textbf{100.0} & \textbf{100.0} & 57.1 & 42.9 \\
\texttt{a03a} & \textbf{100.0} & \textbf{100.0} & 75.0 & \textbf{100.0} & 75.0 & \textbf{100.0} & \textbf{100.0} & \textbf{100.0} \\
\texttt{a06a} & \textbf{100.0} & \textbf{100.0} & \textbf{100.0} & \textbf{100.0} & 66.7 & \textbf{100.0} & \textbf{100.0} & 66.7 \\
\texttt{a06b} & \textbf{100.0} & \textbf{100.0} & 75.0 & \textbf{100.0} & 75.0 & \textbf{100.0} & 50.0 & 75.0 \\
\texttt{a08d} & \textbf{100.0} & 50.0 & \textbf{100.0} & \textbf{100.0} & \textbf{100.0} & \textbf{100.0} & \textbf{100.0} & \textbf{100.0} \\
\texttt{a10a} & \textbf{100.0} & \textbf{100.0} & 66.7 & \textbf{100.0} & \textbf{100.0} & 66.7 & \textbf{100.0} & 0.0$^\dagger$ \\
\texttt{a13b} & \textbf{100.0} & 57.1 & 85.7 & \textbf{100.0} & \textbf{100.0} & 85.7 & 71.4 & 85.7 \\
\texttt{a13d} & \textbf{100.0} & \textbf{100.0} & 83.3 & \textbf{100.0} & 83.3 & \textbf{100.0} & 83.3 & 83.3 \\
\texttt{a15a} & \textbf{100.0} & \textbf{100.0} & 83.3 & \textbf{100.0} & 83.3 & \textbf{100.0} & \textbf{100.0} & \textbf{100.0} \\
\texttt{a15d} & \textbf{100.0} & 0.0 & \textbf{100.0} & \textbf{100.0} & \textbf{100.0} & \textbf{100.0} & \textbf{100.0} & 0.0 \\
\texttt{a16a} & \textbf{100.0} & \textbf{100.0} & \textbf{100.0} & \textbf{100.0} & \textbf{100.0} & \textbf{100.0} & \textbf{100.0} & 33.3 \\
\texttt{a16d} & \textbf{100.0} & 60.0 & \textbf{100.0} & 60.0 & 60.0 & 60.0 & 60.0 & 60.0 \\
\texttt{a18d} & \textbf{100.0} & \textbf{100.0} & 75.0 & 75.0 & 75.0 & 75.0 & \textbf{100.0} & 75.0 \\
\texttt{a23a} & 33.3 & 33.3 & 33.3 & \textbf{100.0} & \textbf{100.0} & \textbf{100.0} & 33.3 & 33.3 \\
\texttt{a25b} & \textbf{100.0} & \textbf{100.0} & \textbf{100.0} & \textbf{100.0} & 80.0 & \textbf{100.0} & \textbf{100.0} & \textbf{100.0} \\
\texttt{a30a} & \textbf{100.0} & \textbf{100.0} & \textbf{100.0} & \textbf{100.0} & \textbf{100.0} & \textbf{100.0} & \textbf{100.0} & \textbf{100.0} \\
\texttt{a30b} & 50.0 & 25.0 & 25.0 & 25.0 & 25.0 & 50.0 & 0.0 & \textbf{100.0} \\
\texttt{a42b} & \textbf{100.0} & \textbf{100.0} & \textbf{100.0} & \textbf{100.0} & \textbf{100.0} & \textbf{100.0} & \textbf{100.0} & \textbf{100.0} \\
\texttt{a48c} & \textbf{100.0} & \textbf{100.0} & \textbf{100.0} & \textbf{100.0} & \textbf{100.0} & \textbf{100.0} & \textbf{100.0} & \textbf{100.0} \\
\texttt{a49a} & \textbf{100.0} & 80.0 & 60.0 & 60.0 & 60.0 & 60.0 & 40.0 & 40.0 \\
\texttt{a49c} & \textbf{80.0} & \textbf{80.0} & \textbf{80.0} & \textbf{80.0} & \textbf{80.0} & \textbf{80.0} & \textbf{80.0} & \textbf{80.0} \\
\bottomrule
\end{tabularx}
\end{table}

\begin{table}[!htbp]
\centering
\caption{Per-task scores (\%) across all 28 Revise tasks ($R_{{\text{{repair}}}} \times R_{{\text{{keep}}}}$). Daggers ($^\dagger$) mark non-delivered runs ($0.0\%$).}
\label{tab:app-revise}
\footnotesize
\setlength{\tabcolsep}{4.0pt}
\renewcommand{\arraystretch}{1.06}
\begin{tabularx}{\textwidth}{l*{8}{>{\raggedleft\arraybackslash}X}}
\toprule
\rowcolor{tbldirect}
\textbf{Task ID} & \textbf{GPT-6.2} & \textbf{GPT-6.1} & \textbf{Kimi 3.1} & \textbf{GPT-5.6} & \textbf{Kimi K3} & \textbf{DeepSeek} & \textbf{Doubao} & \textbf{GLM 5.3} \\
\midrule
\texttt{r04a} & 63.6 & \textbf{90.9} & 72.7 & 45.5 & 45.5 & 36.4 & 54.5 & 36.4 \\
\texttt{r05c} & 71.4 & \textbf{85.7} & \textbf{85.7} & \textbf{85.7} & \textbf{85.7} & \textbf{85.7} & \textbf{85.7} & \textbf{85.7} \\
\texttt{r08a} & \textbf{100.0} & \textbf{100.0} & \textbf{100.0} & \textbf{100.0} & \textbf{100.0} & \textbf{100.0} & \textbf{100.0} & 50.0 \\
\texttt{r08b} & \textbf{100.0} & \textbf{100.0} & \textbf{100.0} & 75.0 & 50.0 & 75.0 & \textbf{100.0} & \textbf{100.0} \\
\texttt{r08c} & 50.0 & \textbf{100.0} & 50.0 & \textbf{100.0} & \textbf{100.0} & \textbf{100.0} & \textbf{100.0} & \textbf{100.0} \\
\texttt{r11a} & \textbf{66.7} & \textbf{66.7} & 44.4 & \textbf{66.7} & 55.6 & 0.0 & 0.0 & \textbf{66.7} \\
\texttt{r14a} & 33.3 & \textbf{66.7} & 25.0 & \textbf{66.7} & 50.0 & 16.7 & \textbf{66.7} & 16.7 \\
\texttt{r14b} & \textbf{100.0} & 66.7 & \textbf{100.0} & 66.7 & 66.7 & \textbf{100.0} & 50.0 & 66.7 \\
\texttt{r14c} & \textbf{75.0} & \textbf{75.0} & \textbf{75.0} & \textbf{75.0} & \textbf{75.0} & \textbf{75.0} & 18.8 & 37.5 \\
\texttt{r17b} & \textbf{100.0} & \textbf{100.0} & 0.0 & \textbf{100.0} & 0.0 & \textbf{100.0} & 44.4 & \textbf{100.0} \\
\texttt{r18a} & \textbf{100.0} & \textbf{100.0} & \textbf{100.0} & 87.5 & \textbf{100.0} & \textbf{100.0} & \textbf{100.0} & \textbf{100.0} \\
\texttt{r18b} & \textbf{100.0} & \textbf{100.0} & \textbf{100.0} & \textbf{100.0} & \textbf{100.0} & \textbf{100.0} & \textbf{100.0} & 80.0 \\
\texttt{r22a} & 66.7 & \textbf{100.0} & 0.0 & 22.2 & 66.7 & 66.7 & \textbf{100.0} & 66.7 \\
\texttt{r22b} & \textbf{100.0} & 0.0 & 60.0 & 60.0 & 0.0 & 60.0 & 0.0 & 60.0 \\
\texttt{r24a} & 18.8 & 37.5 & \textbf{62.5} & 12.5 & 12.5 & 12.5 & 0.0 & 18.8 \\
\texttt{r24b} & 50.0 & \textbf{100.0} & \textbf{100.0} & 31.8 & 36.4 & 63.6 & 31.8 & 72.7 \\
\texttt{r24c} & 11.1 & 11.1 & 22.2 & 11.1 & \textbf{100.0} & 11.1 & 11.1 & 11.1 \\
\texttt{r24d} & 50.0 & 50.0 & 50.0 & 50.0 & 50.0 & 50.0 & \textbf{75.0} & 37.5 \\
\texttt{r26b} & 30.0 & 60.0 & \textbf{80.0} & 60.0 & 60.0 & 0.0$^\dagger$ & 20.0 & 15.0 \\
\texttt{r26c} & 18.8 & 18.8 & 18.8 & \textbf{50.0} & \textbf{50.0} & \textbf{50.0} & 18.8 & 37.5 \\
\texttt{r28a} & 72.7 & \textbf{100.0} & 90.9 & \textbf{100.0} & \textbf{100.0} & 27.3 & 90.9 & \textbf{100.0} \\
\texttt{r30a} & \textbf{100.0} & \textbf{100.0} & 83.3 & 83.3 & \textbf{100.0} & \textbf{100.0} & 83.3 & \textbf{100.0} \\
\texttt{r32c} & \textbf{100.0} & 0.0 & \textbf{100.0} & 66.7 & 0.0 & 66.7 & 0.0 & 0.0 \\
\texttt{r34c} & \textbf{100.0} & \textbf{100.0} & 66.7 & 66.7 & 66.7 & 33.3 & 33.3 & 33.3 \\
\texttt{r34d} & \textbf{100.0} & \textbf{100.0} & 66.7 & 33.3 & 33.3 & 33.3 & 33.3 & \textbf{100.0} \\
\texttt{r36b} & \textbf{100.0} & \textbf{100.0} & 71.4 & 57.1 & \textbf{100.0} & 85.7 & 85.7 & \textbf{100.0} \\
\texttt{r36c} & 50.0 & \textbf{100.0} & 33.3 & \textbf{100.0} & 33.3 & 0.0 & \textbf{100.0} & 33.3 \\
\texttt{r45b} & \textbf{100.0} & \textbf{100.0} & 33.3 & 0.0 & \textbf{100.0} & \textbf{100.0} & \textbf{100.0} & \textbf{100.0} \\
\bottomrule
\end{tabularx}
\end{table}